\documentclass[10pt,twocolumn,letterpaper]{article}

\usepackage[pagenumbers]{cvpr}

\usepackage{cuted}

\usepackage{currfile}

\usepackage{caption}

\makeatletter
\@ifpackageloaded{lineno}{\ifdefined\IfFormatAtLeastTF\IfFormatAtLeastTF{2025-06-01}{%
  \@ifpackagelater{lineno}{2026/03/08}{}{\@ifpackagelater{lineno}{2026/02/16}{%
    \RemoveFromHook{build/column/before}[lineno]%
    \AddToHook{build/column/after}{%
      \setbox\@outputbox\vbox to\ht\@outputbox{%
        \boxmaxdepth\@maxdepth
        \protected@write\@auxout{}{%
          \string\def\string\@LN@column{\if@firstcolumn1\else2\fi}}%
        \unvbox\@outputbox}}%
  }{}}}{}\fi}{}
\makeatother
\usepackage{booktabs,xspace,pifont,multirow,array}
\xspaceaddexceptions{\%}
\newcommand{\cmark}{\ding{51}}
\newcommand{\xmark}{\ding{55}}
\newcommand{\NModels}{21\xspace}
\newcommand{\NTilesMarsOld}{170\xspace}
\newcommand{\NTilesMarsNew}{300\xspace}
\newcommand{\NTilesMoon}{273\xspace}
\newcommand{\NTilesAll}{743\xspace}
\newcommand{\NSitesAll}{15\xspace}
\newcommand{\NConfMarsNew}{17\xspace}

\newcommand{\NConfMoon}{14\xspace}
\newcommand{\NDenMoon}{17\xspace}
\newcommand{\PctMoon}{82\xspace}

\newcommand{\NCentreAgree}{12\xspace}
\newcommand{\NCentreElig}{18\xspace}

\newcommand{\NConfMarsNewHolm}{17\xspace}

\newcommand{\PctMoonHolm}{76\xspace}

\newcommand{\PctMoonMeta}{71\xspace}

\newcommand{\SunDiffMax}{20\xspace}
\newcommand{\SunDiffMedian}{6\xspace}

\newcommand{\LostOnMoon}{Marigold v1 (LCM), Marigold V2, UniDepth V2 S\xspace}
\newcommand{\NotConfMarsNew}{MoGe-3 L, Depth Pro, DP2-S, DP2-B\xspace}
\newcommand{\NOrig}{11\xspace}
\newcommand{\NAdded}{10\xspace}
\newcommand{\NOrigConfMars}{10\xspace}
\newcommand{\NAddedConfMars}{7\xspace}

\newcommand{\PctMoonBonf}{65\xspace}
\newcommand{\NCIMarsAbove}{17\xspace}

\newcommand{\MinCIMars}{0.57\xspace}
\newcommand{\NPermSig}{17\xspace}

\newcommand{\PermMaxConf}{0.007\xspace}

\newcommand{\TuneDevMars}{23\xspace}
\newcommand{\NTuneLeftmn}{7\xspace}
\newcommand{\NTuneRightmn}{10\xspace}
\newcommand{\NTuneLeftmm}{6\xspace}
\newcommand{\NTuneRightmm}{9\xspace}
\newcommand{\TuneDevMoon}{28\xspace}
\newcommand{\NSiteCells}{204\xspace}
\newcommand{\NSiteWithin}{166\xspace}
\newcommand{\SiteDevMedian}{11\xspace}
\newcommand{\SunMinMoon}{41\xspace}
\newcommand{\SunMaxMoon}{303\xspace}

\newcommand{\GainNativeMaxmn}{$+$18\xspace}
\newcommand{\GainMeanMaxmn}{$+$26\xspace}
\newcommand{\GainNativeMinmn}{$-$2\xspace}
\newcommand{\TopMetaMaxmn}{86\xspace}
\newcommand{\NTopBelowHalfmm}{12\xspace}
\newcommand{\GainNativeMaxmm}{$+$27\xspace}
\newcommand{\GainMeanMaxmm}{$+$26\xspace}
\newcommand{\GainNativeMinmm}{$-$8\xspace}
\newcommand{\TopMetaMaxmm}{74\xspace}
\newcommand{\WilMaxConfMars}{4\cdot10^{-10}\xspace}
\newcommand{\CISynReal}{[$-$0.23, $+$0.63]\xspace}

\newcommand{\CIMnMm}{[$+$0.19, $+$0.87]\xspace}

\newcommand{\BumpPilotMax}{8\xspace}

\newcommand{\RhoSynReal}{$+$0.23\xspace}
\newcommand{\PSynReal}{0.31\xspace}
\newcommand{\RhoMoMn}{$+$0.90\xspace}
\newcommand{\RhoMnMm}{$+$0.63\xspace}

\makeatletter
\expandafter\def\csname bc@da2s@cfmn\endcsname{54/0}
\expandafter\def\csname bc@da2s@cfmm\endcsname{32/0}
\expandafter\def\csname bc@da2b@cfmn\endcsname{35/3}
\expandafter\def\csname bc@da2b@cfmm\endcsname{36/0}
\expandafter\def\csname bc@da2l@cfmn\endcsname{33/1}
\expandafter\def\csname bc@da2l@cfmm\endcsname{31/0}
\expandafter\def\csname bc@da3s@cfmn\endcsname{13/2}
\expandafter\def\csname bc@da3s@cfmm\endcsname{10/1}
\expandafter\def\csname bc@da3b@cfmn\endcsname{13/4}
\expandafter\def\csname bc@da3b@cfmm\endcsname{7/4}
\expandafter\def\csname bc@da3l@cfmn\endcsname{16/2}
\expandafter\def\csname bc@da3l@cfmm\endcsname{13/0}
\expandafter\def\csname bc@moge@cfmn\endcsname{18/2}
\expandafter\def\csname bc@moge@cfmm\endcsname{5/1}
\expandafter\def\csname bc@moge3l@cfmn\endcsname{16/5}
\expandafter\def\csname bc@moge3l@cfmm\endcsname{5/2}
\expandafter\def\csname bc@moge3g@cfmn\endcsname{57/1}
\expandafter\def\csname bc@moge3g@cfmm\endcsname{19/0}
\expandafter\def\csname bc@dpt_hybrid@cfmn\endcsname{26/1}
\expandafter\def\csname bc@dpt_hybrid@cfmm\endcsname{15/0}
\expandafter\def\csname bc@dpt_large@cfmn\endcsname{31/1}
\expandafter\def\csname bc@dpt_large@cfmm\endcsname{12/0}
\expandafter\def\csname bc@depthpro@cfmn\endcsname{5/6}
\expandafter\def\csname bc@depthpro@cfmm\endcsname{0/6}
\expandafter\def\csname bc@dp2s@cfmn\endcsname{4/5}
\expandafter\def\csname bc@dp2s@cfmm\endcsname{3/3}
\expandafter\def\csname bc@dp2b@cfmn\endcsname{4/8}
\expandafter\def\csname bc@dp2b@cfmm\endcsname{3/3}
\expandafter\def\csname bc@dp2l@cfmn\endcsname{16/1}
\expandafter\def\csname bc@dp2l@cfmm\endcsname{4/0}
\expandafter\def\csname bc@dp2h@cfmn\endcsname{49/0}
\expandafter\def\csname bc@dp2h@cfmm\endcsname{37/0}
\expandafter\def\csname bc@marigold@cfmn\endcsname{12/2}
\expandafter\def\csname bc@marigold@cfmm\endcsname{1/0}
\expandafter\def\csname bc@marigold2@cfmn\endcsname{52/2}
\expandafter\def\csname bc@marigold2@cfmm\endcsname{5/3}
\expandafter\def\csname bc@unid2s@cfmn\endcsname{10/1}
\expandafter\def\csname bc@unid2s@cfmm\endcsname{1/2}
\expandafter\def\csname bc@unid2b@cfmn\endcsname{10/0}
\expandafter\def\csname bc@unid2b@cfmm\endcsname{1/0}
\expandafter\def\csname bc@unid2l@cfmn\endcsname{19/4}
\expandafter\def\csname bc@unid2l@cfmm\endcsname{3/2}
\expandafter\def\csname bc@vggto@cfmn\endcsname{34/1}
\expandafter\def\csname bc@vggto@cfmm\endcsname{8/0}
\expandafter\def\csname bc@da2s@sy\endcsname{59/1}
\expandafter\def\csname bc@da2s@tx\endcsname{3/2}
\expandafter\def\csname bc@da2s@mo\endcsname{80/9}
\expandafter\def\csname bc@da2s@mn\endcsname{176/4}
\expandafter\def\csname bc@da2s@mm\endcsname{128/8}
\expandafter\def\csname bc@da2b@sy\endcsname{179/0}
\expandafter\def\csname bc@da2b@tx\endcsname{1/1}
\expandafter\def\csname bc@da2b@mo\endcsname{76/10}
\expandafter\def\csname bc@da2b@mn\endcsname{109/12}
\expandafter\def\csname bc@da2b@mm\endcsname{115/9}
\expandafter\def\csname bc@da2l@sy\endcsname{202/1}
\expandafter\def\csname bc@da2l@tx\endcsname{2/1}
\expandafter\def\csname bc@da2l@mo\endcsname{43/7}
\expandafter\def\csname bc@da2l@mn\endcsname{80/11}
\expandafter\def\csname bc@da2l@mm\endcsname{93/5}
\expandafter\def\csname bc@da3s@sy\endcsname{177/3}
\expandafter\def\csname bc@da3s@tx\endcsname{62/61}
\expandafter\def\csname bc@da3s@mo\endcsname{48/20}
\expandafter\def\csname bc@da3s@mn\endcsname{76/34}
\expandafter\def\csname bc@da3s@mm\endcsname{65/21}
\expandafter\def\csname bc@da3b@sy\endcsname{156/126}
\expandafter\def\csname bc@da3b@tx\endcsname{100/92}
\expandafter\def\csname bc@da3b@mo\endcsname{63/14}
\expandafter\def\csname bc@da3b@mn\endcsname{86/32}
\expandafter\def\csname bc@da3b@mm\endcsname{67/19}
\expandafter\def\csname bc@da3l@sy\endcsname{81/118}
\expandafter\def\csname bc@da3l@tx\endcsname{99/95}
\expandafter\def\csname bc@da3l@mo\endcsname{63/8}
\expandafter\def\csname bc@da3l@mn\endcsname{100/28}
\expandafter\def\csname bc@da3l@mm\endcsname{77/30}
\expandafter\def\csname bc@moge@sy\endcsname{203/2}
\expandafter\def\csname bc@moge@tx\endcsname{49/76}
\expandafter\def\csname bc@moge@mo\endcsname{36/8}
\expandafter\def\csname bc@moge@mn\endcsname{65/12}
\expandafter\def\csname bc@moge@mm\endcsname{37/13}
\expandafter\def\csname bc@moge3l@sy\endcsname{296/1}
\expandafter\def\csname bc@moge3l@tx\endcsname{50/75}
\expandafter\def\csname bc@moge3l@mo\endcsname{19/17}
\expandafter\def\csname bc@moge3l@mn\endcsname{49/32}
\expandafter\def\csname bc@moge3l@mm\endcsname{40/15}
\expandafter\def\csname bc@moge3g@sy\endcsname{420/5}
\expandafter\def\csname bc@moge3g@tx\endcsname{94/94}
\expandafter\def\csname bc@moge3g@mo\endcsname{68/4}
\expandafter\def\csname bc@moge3g@mn\endcsname{142/13}
\expandafter\def\csname bc@moge3g@mm\endcsname{116/9}
\expandafter\def\csname bc@dpt_hybrid@sy\endcsname{141/4}
\expandafter\def\csname bc@dpt_hybrid@tx\endcsname{13/18}
\expandafter\def\csname bc@dpt_hybrid@mo\endcsname{83/6}
\expandafter\def\csname bc@dpt_hybrid@mn\endcsname{139/15}
\expandafter\def\csname bc@dpt_hybrid@mm\endcsname{88/37}
\expandafter\def\csname bc@dpt_large@sy\endcsname{137/18}
\expandafter\def\csname bc@dpt_large@tx\endcsname{22/30}
\expandafter\def\csname bc@dpt_large@mo\endcsname{88/11}
\expandafter\def\csname bc@dpt_large@mn\endcsname{148/19}
\expandafter\def\csname bc@dpt_large@mm\endcsname{91/19}
\expandafter\def\csname bc@depthpro@sy\endcsname{18/1}
\expandafter\def\csname bc@depthpro@tx\endcsname{19/25}
\expandafter\def\csname bc@depthpro@mo\endcsname{31/21}
\expandafter\def\csname bc@depthpro@mn\endcsname{60/45}
\expandafter\def\csname bc@depthpro@mm\endcsname{32/56}
\expandafter\def\csname bc@dp2s@sy\endcsname{17/2}
\expandafter\def\csname bc@dp2s@tx\endcsname{90/88}
\expandafter\def\csname bc@dp2s@mo\endcsname{27/27}
\expandafter\def\csname bc@dp2s@mn\endcsname{57/39}
\expandafter\def\csname bc@dp2s@mm\endcsname{41/41}
\expandafter\def\csname bc@dp2b@sy\endcsname{19/113}
\expandafter\def\csname bc@dp2b@tx\endcsname{17/19}
\expandafter\def\csname bc@dp2b@mo\endcsname{28/28}
\expandafter\def\csname bc@dp2b@mn\endcsname{53/51}
\expandafter\def\csname bc@dp2b@mm\endcsname{40/45}
\expandafter\def\csname bc@dp2l@sy\endcsname{61/21}
\expandafter\def\csname bc@dp2l@tx\endcsname{47/63}
\expandafter\def\csname bc@dp2l@mo\endcsname{44/14}
\expandafter\def\csname bc@dp2l@mn\endcsname{73/10}
\expandafter\def\csname bc@dp2l@mm\endcsname{39/13}
\expandafter\def\csname bc@dp2h@sy\endcsname{24/17}
\expandafter\def\csname bc@dp2h@tx\endcsname{73/54}
\expandafter\def\csname bc@dp2h@mo\endcsname{87/0}
\expandafter\def\csname bc@dp2h@mn\endcsname{129/11}
\expandafter\def\csname bc@dp2h@mm\endcsname{129/6}
\expandafter\def\csname bc@marigold@sy\endcsname{36/18}
\expandafter\def\csname bc@marigold@tx\endcsname{36/16}
\expandafter\def\csname bc@marigold@mo\endcsname{59/7}
\expandafter\def\csname bc@marigold@mn\endcsname{100/10}
\expandafter\def\csname bc@marigold@mm\endcsname{42/26}
\expandafter\def\csname bc@marigold2@sy\endcsname{97/30}
\expandafter\def\csname bc@marigold2@tx\endcsname{30/35}
\expandafter\def\csname bc@marigold2@mo\endcsname{85/10}
\expandafter\def\csname bc@marigold2@mn\endcsname{157/18}
\expandafter\def\csname bc@marigold2@mm\endcsname{51/36}
\expandafter\def\csname bc@unid2s@sy\endcsname{51/56}
\expandafter\def\csname bc@unid2s@tx\endcsname{5/4}
\expandafter\def\csname bc@unid2s@mo\endcsname{44/10}
\expandafter\def\csname bc@unid2s@mn\endcsname{74/17}
\expandafter\def\csname bc@unid2s@mm\endcsname{36/25}
\expandafter\def\csname bc@unid2b@sy\endcsname{10/119}
\expandafter\def\csname bc@unid2b@tx\endcsname{7/4}
\expandafter\def\csname bc@unid2b@mo\endcsname{52/6}
\expandafter\def\csname bc@unid2b@mn\endcsname{102/10}
\expandafter\def\csname bc@unid2b@mm\endcsname{34/15}
\expandafter\def\csname bc@unid2l@sy\endcsname{4/17}
\expandafter\def\csname bc@unid2l@tx\endcsname{0/1}
\expandafter\def\csname bc@unid2l@mo\endcsname{38/23}
\expandafter\def\csname bc@unid2l@mn\endcsname{83/13}
\expandafter\def\csname bc@unid2l@mm\endcsname{46/19}
\expandafter\def\csname bc@vggto@sy\endcsname{139/3}
\expandafter\def\csname bc@vggto@tx\endcsname{98/97}
\expandafter\def\csname bc@vggto@mo\endcsname{76/4}
\expandafter\def\csname bc@vggto@mn\endcsname{125/9}
\expandafter\def\csname bc@vggto@mm\endcsname{71/10}
\newcommand{\bc}[2]{\csname bc@#1@#2\endcsname}
\makeatother
\newcommand{\ENTiles}{300\xspace}
\newcommand{\ENBlocks}{6\xspace}
\newcommand{\ENDen}{17\xspace}
\newcommand{\ENConfRGB}{12\xspace}
\newcommand{\EShareRGB}{71\xspace}
\newcommand{\ENConfGrey}{14\xspace}

\newcommand{\ENHolm}{11\xspace}
\newcommand{\EShareHolm}{65\xspace}
\newcommand{\ENBlockRGB}{12\xspace}
\newcommand{\ENBlockGrey}{16\xspace}

\newcommand{\ETuneMax}{14\xspace}
\newcommand{\ENSiteMin}{10\xspace}
\newcommand{\ENativeAz}{162\xspace}
\newcommand{\ENativeR}{0.84\xspace}

\newcommand{\ENGainPos}{20\xspace}
\newcommand{\ETopCeil}{98\xspace}
\newcommand{\EDPOldbc}{13/31\xspace}
\newcommand{\EDPBlocks}{5\xspace}

\newcommand{\ENaNRows}{8\xspace}
\newcommand{\ENaNModels}{DP2-S and DP2-B\xspace}
\newcommand{\ENaNChanged}{DP2-B\xspace}
\newcommand{\ENaNbc}{57/31\xspace}
\newcommand{\ENaNp}{0.007\xspace}
\newcommand{\EGainOneEighty}{33\xspace}
\newcommand{\EGainOneEightyModel}{DP2-L\xspace}
\newcommand{\ENGainOneEightyPos}{20\xspace}
\newcommand{\ENBelowMean}{20\xspace}
\newcommand{\EYearGapMax}{6\xspace}
\newcommand{\EYearGapMedian}{3\xspace}
\expandafter\def\csname ebc@da2s@rgb\endcsname{86/8}
\expandafter\def\csname ebc@da2b@rgb\endcsname{21/5}
\expandafter\def\csname ebc@da2l@rgb\endcsname{16/2}
\expandafter\def\csname ebc@da3s@rgb\endcsname{119/24}
\expandafter\def\csname ebc@da3b@rgb\endcsname{116/32}
\expandafter\def\csname ebc@da3l@rgb\endcsname{89/23}
\expandafter\def\csname ebc@moge@rgb\endcsname{16/5}
\expandafter\def\csname ebc@moge3l@rgb\endcsname{12/3}
\expandafter\def\csname ebc@moge3g@rgb\endcsname{9/4}
\expandafter\def\csname ebc@dpt_hybrid@rgb\endcsname{86/34}
\expandafter\def\csname ebc@dpt_large@rgb\endcsname{96/28}
\expandafter\def\csname ebc@depthpro@rgb\endcsname{31/13}
\expandafter\def\csname ebc@dp2s@rgb\endcsname{104/35}
\expandafter\def\csname ebc@dp2b@rgb\endcsname{57/32}
\expandafter\def\csname ebc@dp2l@rgb\endcsname{121/13}
\expandafter\def\csname ebc@dp2h@rgb\endcsname{54/9}
\expandafter\def\csname ebc@marigold@rgb\endcsname{33/40}
\expandafter\def\csname ebc@marigold2@rgb\endcsname{92/37}
\expandafter\def\csname ebc@unid2s@rgb\endcsname{103/12}
\expandafter\def\csname ebc@unid2b@rgb\endcsname{45/3}
\expandafter\def\csname ebc@unid2l@rgb\endcsname{13/4}
\expandafter\def\csname ebc@vggto@rgb\endcsname{26/7}
\expandafter\def\csname ebc@da2s@grey\endcsname{89/11}
\expandafter\def\csname ebc@da2b@grey\endcsname{23/7}
\expandafter\def\csname ebc@da2l@grey\endcsname{17/8}
\expandafter\def\csname ebc@da3s@grey\endcsname{92/28}
\expandafter\def\csname ebc@da3b@grey\endcsname{101/30}
\expandafter\def\csname ebc@da3l@grey\endcsname{83/39}
\expandafter\def\csname ebc@moge@grey\endcsname{23/9}
\expandafter\def\csname ebc@moge3l@grey\endcsname{15/6}
\expandafter\def\csname ebc@moge3g@grey\endcsname{22/4}
\expandafter\def\csname ebc@dpt_hybrid@grey\endcsname{100/21}
\expandafter\def\csname ebc@dpt_large@grey\endcsname{107/32}
\expandafter\def\csname ebc@depthpro@grey\endcsname{68/17}
\expandafter\def\csname ebc@dp2s@grey\endcsname{80/51}
\expandafter\def\csname ebc@dp2b@grey\endcsname{55/33}
\expandafter\def\csname ebc@dp2l@grey\endcsname{105/14}
\expandafter\def\csname ebc@dp2h@grey\endcsname{61/13}
\expandafter\def\csname ebc@marigold@grey\endcsname{36/27}
\expandafter\def\csname ebc@marigold2@grey\endcsname{118/33}
\expandafter\def\csname ebc@unid2s@grey\endcsname{102/13}
\expandafter\def\csname ebc@unid2b@grey\endcsname{50/10}
\expandafter\def\csname ebc@unid2l@grey\endcsname{14/2}
\expandafter\def\csname ebc@vggto@grey\endcsname{26/8}
\newcommand{\ebc}[2]{\csname ebc@#1@#2\endcsname}
\newcommand{\ECanMed}{24\xspace}

\newcommand{\ECanLessRGB}{13\xspace}
\newcommand{\ECanNRGB}{20\xspace}

\newcommand{\ECanPRGBTie}{0.38\xspace}
\newcommand{\ECanPRGB}{0.26\xspace}
\newcommand{\ECanLessGrey}{19\xspace}
\newcommand{\ECanPGrey}{$<$0.001\xspace}
\newcommand{\ECanBlockMin}{2\xspace}
\newcommand{\ECanBlockMax}{63\xspace}
\newcommand{\RNDen}{17\xspace}
\newcommand{\RNConfMars}{17\xspace}
\newcommand{\RNConfMoon}{17\xspace}
\newcommand{\RNConfEarth}{14\xspace}

\newcommand{\RNHolmMars}{17\xspace}
\newcommand{\RNHolmEarth}{13\xspace}
\newcommand{\RNSiteMars}{17\xspace}
\newcommand{\RNConfAllMars}{21\xspace}

\newcommand{\RNLightGeoAll}{48\xspace}
\newcommand{\RNGeoCIZero}{46\xspace}
\newcommand{\RGeoMaxAbs}{0.11\xspace}
\newcommand{\RLightMinMars}{0.18\xspace}
\newcommand{\RLightMaxMars}{0.64\xspace}

\newcommand{\RTuneMax}{28\xspace}
\newcommand{\RTopEarthNotMin}{93\xspace}
\newcommand{\RTopEarthNotMax}{97\xspace}
\newcommand{\RNotEarth}{DA2-B, DA2-L, UniDepth V2 L\xspace}
\newcommand{\RRhoMars}{+0.77\xspace}
\newcommand{\RCIMars}{[+0.43, +0.93]\xspace}
\newcommand{\RRhoMoon}{+0.75\xspace}
\newcommand{\RCIMoon}{[+0.41, +0.92]\xspace}
\newcommand{\RRhoEarth}{+0.69\xspace}
\newcommand{\RCIEarth}{[+0.41, +0.85]\xspace}
\newcommand{\RNTiles}{873\xspace}

\newcommand{\RNMoonMissConf}{3\xspace}

\newcommand{\REarthMissConf}{MoGe-2, MoGe-3\,g and Marigold v1\xspace}

\newcommand{\RbcMarigoldEarth}{80/11\xspace}
\newcommand{\PLightGrossMars}{37\xspace}
\newcommand{\PGeoGrossMars}{22\xspace}

\newcommand{\PSynMars}{+0.09\xspace}

\newcommand{\PDiffCIMars}{[+0.26, +1.12]\xspace}

\newcommand{\PCropMinMars}{0.994\xspace}

\newcommand{\POffMars}{1\xspace}
\newcommand{\PLightGrossMoon}{41\xspace}
\newcommand{\PGeoGrossMoon}{27\xspace}
\newcommand{\PLosoMoonMin}{11\xspace}
\newcommand{\PLosoMoonMax}{14\xspace}

\newcommand{\PLosoMoonPass}{5\xspace}
\newcommand{\PLosoThreeMoonPass}{6\xspace}

\newcommand{\PLofoMoonMin}{79\xspace}
\newcommand{\PLofoMoonMax}{93\xspace}
\newcommand{\PSynMoon}{+0.36\xspace}

\newcommand{\PDiffCIMoon}{[$-$0.05, +0.84]\xspace}

\newcommand{\PCropMinMoon}{0.997\xspace}

\newcommand{\POffMoon}{1\xspace}
\newcommand{\PLightGrossEarth}{37\xspace}
\newcommand{\PGeoGrossEarth}{13\xspace}
\newcommand{\PLosoEarthMin}{11\xspace}
\newcommand{\PLosoEarthMax}{12\xspace}

\newcommand{\PLosoEarthPass}{2\xspace}
\newcommand{\PLosoThreeEarthPass}{4\xspace}
\newcommand{\PLofoEarthPass}{5\xspace}
\newcommand{\PLofoEarthMin}{64\xspace}
\newcommand{\PLofoEarthMax}{80\xspace}
\newcommand{\PSynEarth}{$-$0.28\xspace}

\newcommand{\PDiffCIEarth}{[+0.34, +1.45]\xspace}

\newcommand{\PCropMedEarth}{0.9991\xspace}
\newcommand{\PCropMinEarth}{0.812\xspace}
\newcommand{\PCropBelowEarth}{53\xspace}
\newcommand{\POffEarth}{4\xspace}
\newcommand{\PRotRPos}{21\xspace}
\newcommand{\PRotRMed}{+0.10\xspace}
\newcommand{\PRotRMin}{+0.009\xspace}
\newcommand{\PRotSixBlocks}{18\xspace}
\newcommand{\PDPrNat}{0.02\xspace}
\newcommand{\PDPrRot}{0.28\xspace}
\newcommand{\PDPBetter}{249\xspace}
\newcommand{\PDPUp}{37\xspace}
\newcommand{\PDPDown}{1\xspace}
\newcommand{\PCropKept}{247\xspace}
\newcommand{\PCropGainPos}{20\xspace}
\newcommand{\PCropDPGain}{35\xspace}

\newcommand{\NCIAboveMars}{17\xspace}

\newcommand{\ShareMedMars}{0.88\xspace}

\newcommand{\NCIAboveMoon}{15\xspace}

\newcommand{\ShareMedMoon}{0.73\xspace}

\newcommand{\NCIAboveEarth}{15\xspace}

\newcommand{\ShareMedEarth}{0.78\xspace}

\newcommand{\DPMoonHi}{0.495\xspace}
\newcommand{\PermMarsMax}{0.031\xspace}
\newcommand{\PermMarsMin}{0.016\xspace}

\newcommand{\TZeroRenD}{0\xspace}
\newcommand{\TZeroImgD}{4\xspace}
\newcommand{\TZeroMoonRenD}{3\xspace}
\newcommand{\TZeroMoonImgD}{3\xspace}
\newcommand{\TZeroEarthRenD}{5\xspace}
\newcommand{\TZeroEarthImgD}{2\xspace}
\newcommand{\TZeroRenH}{0\xspace}
\newcommand{\TZeroImgH}{1\xspace}
\newcommand{\TZeroMoonRenH}{3\xspace}
\newcommand{\TZeroMoonImgH}{1\xspace}
\newcommand{\TZeroEarthRenH}{5\xspace}
\newcommand{\TZeroEarthImgH}{5\xspace}
\newcommand{\TZeroRenU}{1\xspace}
\newcommand{\TZeroImgU}{5\xspace}
\newcommand{\TZeroMoonRenU}{3\xspace}
\newcommand{\TZeroMoonImgU}{5\xspace}
\newcommand{\TZeroEarthRenU}{5\xspace}
\newcommand{\TZeroEarthImgU}{4\xspace}
\newcommand{\TTopMin}{$+0.96$\xspace}
\newcommand{\TBottomMax}{$-0.97$\xspace}
\newcommand{\TEarthAccMin}{91\xspace}
\newcommand{\TMoonAccMax}{43\xspace}
\newcommand{\TMarsAccMin}{42\xspace}
\newcommand{\TMarsAccMax}{75\xspace}
\newcommand{\TOwnMinSide}{99\xspace}
\newcommand{\TOwnMinAll}{89\xspace}
\newcommand{\TSDMinD}{3.4\xspace}
\newcommand{\TSDMaxD}{4.8\xspace}
\newcommand{\TPhMinD}{0.92\xspace}
\newcommand{\TPhMaxD}{0.96\xspace}
\newcommand{\TAllUpD}{1\xspace}
\newcommand{\TAllDownD}{3\xspace}
\newcommand{\TSDMinH}{2.0\xspace}
\newcommand{\TSDMaxH}{3.0\xspace}
\newcommand{\TPhMinH}{0.85\xspace}
\newcommand{\TPhMaxH}{0.93\xspace}
\newcommand{\TAllUpH}{5\xspace}

\newcommand{\TAllUpU}{1\xspace}
\newcommand{\TAllDownU}{1\xspace}
\definecolor{cvprblue}{rgb}{0.21,0.49,0.74}
\usepackage[pagebackref,breaklinks,colorlinks,allcolors=cvprblue]{hyperref}

\patchcmd{\abstract}{\it\ignorespaces}{\bfseries\boldmath\ignorespaces}{}{\GenericError{}{abstract patch failed}{}{}}
\def\confName{ICCV}
\def\confYear{2027}

\title{Upside-Down Craters and Inverted Mountains:\\
A Light-from-Above Prior in Monocular Depth Foundation Models}

\author{Mehran Tarif$^{1}$ \qquad Fatemeh Moradi$^{1}$ \qquad Mohammadhossein Homaei$^{2}$ \qquad Davide Quaglia$^{1}$\\
$^{1}$Department of Computer Science, University of Verona, Italy\\
$^{2}$Department of Computer Systems and Telematics Engineering, University of Extremadura,\\
C\'aceres, Extremadura, Spain\\
{\tt\small \{mehran.tarifhokmabadi, fatemeh.moradi, davide.quaglia\}@univr.it}\\
{\tt\small homaei@unex.es and homaei@ieee.org}}

\newcommand{\availabilitynote}{The links to the code, the per-image results and the planetary tiles are given before the
references.}
\begin{document}
\maketitle
\begin{abstract}
A crater lit from one side looks like a dome lit from the other. Humans resolve this ambiguity by assuming that light
comes from above. We show that many monocular depth foundation models behave as if they made the same assumption, and that this has a
practical cost. Maps and orthophotos are shown north up, so at northern latitudes the Sun is near the bottom of the
image, and some of these models turn ridges into valleys. We use orbital images of Mars and the Moon and aerial images of
Earth, where terrain models give the true relief. Each terrain tile is shown to a model in 12 orientations, and we
count how often the sign of the predicted relief flips when the light moves from the top of the image to the bottom.
The main tests were specified in advance, on sites chosen by written rules before any result was seen. On six new
Mars sites, \NConfMarsNew of \NModels models show a light-from-above prior. Of those \NDenMoon, \NConfMoon show it
again on six lunar sites and \ENConfRGB on six Swiss sites in colour. Both meet the pre-specified 70\%; the Moon falls below it under a Bonferroni correction and Earth under its
pre-specified Holm correction. When we render the true terrain and move only the light, all \RNConfAllMars models show the prior on Mars. Turning the terrain under a fixed light also changes predictions,
but about equally in both directions. In a post-hoc analysis, a plain $180^\circ$ rotation raises accuracy on the Swiss
tiles for \ENGainOneEightyPos of 21 models, by up to \EGainOneEighty points. In a pre-specified experiment, training on rendered terrain lit from the top or the bottom sets the direction of the prior
in all 30 networks (two fine-tuned models and a U-Net trained from random weights), so the light seen in training is
sufficient to set its direction. We release the planetary tiles, the code and all per-image results.
\end{abstract}
\section{Introduction}
\label{sec:intro}

\begin{figure*}[t]
  \centering
  \includegraphics[width=0.74\linewidth]{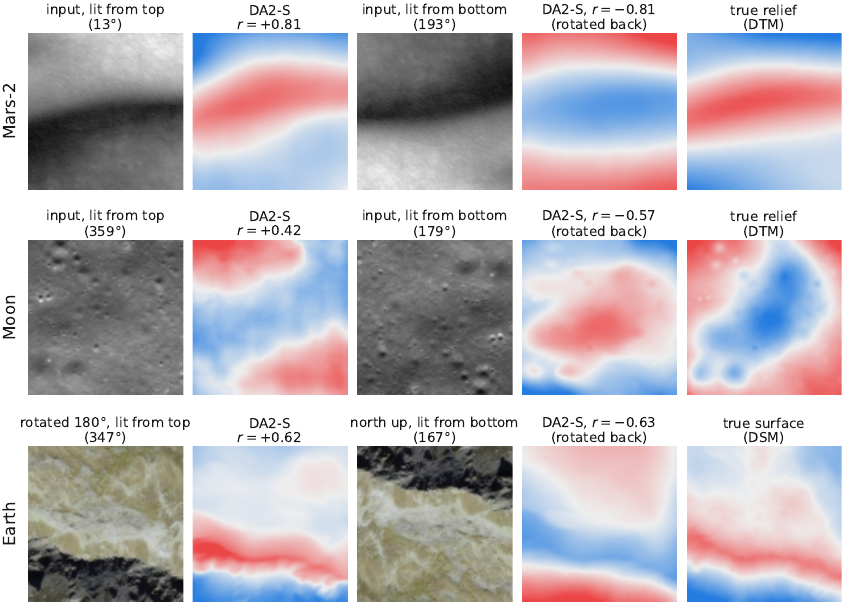}
  \caption{The same terrain, shown to the same model twice. Lit from the top of the image, Depth Anything V2 S
  recovers the relief (second column). After a rotation that puts the light at the bottom, it predicts the inverse
  relief (fourth column, rotated back for comparison). Top: dunes on Mars (HiRISE, Mars-2 set). Middle: a shallow
  lunar depression in the highlands (LROC NAC, Moon set), which becomes a mound when lit from below. Bottom: a Swiss
  mountain ridge (SWISSIMAGE and swissSURFACE3D, \copyright\,swisstopo); as published, north up, it is lit from below
  and the ridge becomes a valley. Red is raised and blue is sunken, after removing a plane. $r$: Pearson correlation
  with the true relief. The tiles were chosen as the clearest flips for this model (over all Mars-2 tiles, over the
  bowl-shaped lunar tiles, and over the Earth tiles lit from near the bottom when north up), so they illustrate the
  effect rather than measure it; \cref{tab:main} gives the counts.}
  \label{fig:teaser}
\end{figure*}

Give a monocular depth foundation
model~\cite{yang2024da2,bochkovskii2025depthpro,wang2025moge2,ke2024marigold} an aerial photograph of the Alps as it
is published, north up, and it may turn the ridges into valleys (\cref{fig:teaser}, bottom). Rotate the photograph by
$180^\circ$, and the same model recovers them. The cause is an old ambiguity. A crater lit from one side and a dome
lit from the opposite side can produce the same image. Human observers resolve it by assuming that light comes from
above~\cite{ramachandran1988,mamassian2001}. On Earth this is a good bet, because we see most scenes upright under the
sun or a ceiling lamp. Depth models are trained mostly on upright photographs, so they may have learned the same bet.
They are now also applied to images that have no natural ``up'': orbital and aerial images, microscopy, endoscopy.
There the light can come from any side of the image, and a model that assumes light from the top turns craters into
domes depending only on how the image happened to be rotated. For maps and orthophotos the rotation is not even
random: they are shown north up, and at northern mid-latitudes the Sun is in the south, near the bottom of the image.

We use ``light-from-above prior'' in a behavioural sense: the predicted relief is more often correct when the light
comes from the top of the image than from the bottom. We make no claim about an internal representation.

We test this directly (\cref{fig:teaser}). For each tile of real terrain with a known DTM, we show a model the same
tile lit from the top and lit from the bottom of the image, and count how often the sign of the predicted relief
flips in each direction. If accuracy does not depend on the light direction, flips in the two directions are equally likely.
Planetary images suit this test. There is one light source, shading is the dominant relief cue, and stereo DTMs give
the true height. We then repeat the test on colour aerial images of the Swiss Alps and Prealps, which are closer to
the photographs the models were trained on. Finally, we render the true terrain and move only the light, to
separate the light from the orientation of the terrain. We test \NModels models from eight families.

The main tests were specified in advance (\cref{sec:prereg}). A first look at three Mars sites suggested the prior.
We then fixed the metric and the decision rules, chose six new Mars sites and six lunar sites by written rules, and
only then ran the models on them. The Earth test, the relighting control and a training experiment followed, each with its own advance specification. Our contributions are:
\begin{itemize}
  \item A paired flip test that isolates an orientation prior from tile difficulty, and two analyses that separate a
  light prior from other effects of rotating the image: a 12-orientation tuning analysis and a pre-specified relighting
  control that moves only the light over the true terrain.
  \item Evidence that most of the tested depth foundation models behave as if light came from above:
  \NConfMarsNew of \NModels on six new Mars sites, and of those \NDenMoon, \NConfMoon on the Moon and \ENConfRGB on colour aerial images of Earth, and all \RNConfMars on renders of the Mars
terrain in which only the light moves. The result holds at the level of sites, not only tiles, and we report how it changes
  under stricter analyses.
  \item On renders of Martian and lunar terrain with shading alone all \RNConfAllMars models show the prior; on real images its strength differs between models of
the same family, with no consistent relation to size. Rotating the input
  so that the Sun is at the top raises relief-sign accuracy by up to \GainNativeMaxmm points on the Moon, using only
  the metadata. North-up aerial images are lit from below, and a plain $180^\circ$ rotation gains up to \EGainOneEighty points (post hoc).
  \item A pre-specified training experiment: in two fine-tuned models and a U-Net trained from random weights, the training
  light sets the direction of the prior in all 30 networks trained with light from one side. Under light from all directions,
  our criterion for removing the prior is not met on the Mars-2 renders; on the Mars-2 images it is met for DA2-S and the U-Net.
  \item Evidence that a shading probe on synthetic shapes does not reliably predict the behaviour on real terrain (Spearman
  \RhoSynReal, 95\% CI \CISynReal), while the same shading of the true terrain tracks it (\RRhoMars on Mars-2;
  exploratory).
  \item A test set of \NTilesAll tiles from \NSitesAll planetary sites with true relief, the coordinates of the
  \ENTiles Earth tiles, the code and all per-image results.
\end{itemize}
\section{Related work}
\label{sec:related}

\paragraph{The light-from-above prior in human vision.}
Shading alone does not determine shape. Under an unknown light, a surface and its mirror image in depth can produce the
same image, and more generally shape is fixed only up to the bas-relief ambiguity~\cite{belhumeur1999}. Classical
shape from shading therefore assumes that the light direction is known~\cite{horn}. Humans resolve the ambiguity with
a prior. Shaded disks are seen as bumps or dents depending on where the light seems to come
from~\cite{ramachandran1988}. The assumed light is above the head and biased to the left~\cite{sun1998,mamassian2001}.
The prior is not fixed: it is changed by active experience with a scene~\cite{adams2004}. We ask whether depth
networks trained on large photo collections have acquired a comparable prior.

\paragraph{What monocular depth networks rely on.}
Van Dijk and de Croon~\cite{vandijk2019} showed that a self-supervised depth network judges the distance of obstacles
by their vertical position in the image rather than by their apparent size. DepthCues~\cite{danier2025depthcues}
probes large vision models for human-like monocular depth cues. Depth estimators can also be fooled by 3D visual
illusions~\cite{yao2025illusion}. Han \etal~\cite{han2024multistable} show that a diffusion model trained on small
shading patches produces multistable, human-like interpretations of ambiguous shading. Closest to our question,
Mima \etal~\cite{mima2021crater} found that a self-supervised depth network (MonoDepth) sees a synthetic shaded
disk as convex when it is lit from the top and slightly concave when it is lit from the bottom, as in the human crater
illusion. This leaves open whether the effect holds on natural terrain with measured relief, whether it can be
separated from sensitivity to image rotation, whether synthetic shapes predict it, and what it costs in practice. We
address these questions with 21 current depth foundation models and with sites and rules fixed in advance.

\paragraph{Monocular depth foundation models.}
Depth networks trained on mixed data, starting with MiDaS~\cite{ranftl2022midas} and DPT~\cite{ranftl2021dpt}, have
grown into foundation models for relative depth~\cite{yang2024da2,da3,ke2024marigold,marigold2}, for metric depth
and geometry~\cite{bochkovskii2025depthpro,depthpro2,piccinelli2024unidepth,piccinelli2025unidepthv2,wang2025moge,%
wang2025moge2,moge3}, and for multi-view geometry~\cite{wang2025vggt,vggtomega}. They are evaluated on terrestrial
benchmarks of upright photographs, where gravity, and usually the light, come from a fixed side of the image. How these models behave when the image orientation is arbitrary has received little attention.

\paragraph{Topography from single orbital images.}
Single-image topography is useful in planetary science because stereo coverage is sparse. Learned single-view methods
have been trained on HiRISE DTMs~\cite{madnet2021}. Photoclinometry, the classical alternative, uses the known solar
geometry. HiRISE~\cite{mcewen2007,kirk2008} and LROC NAC~\cite{robinson2010,henriksen2017} stereo DTMs give the ground
truth we use. They also give an orbital setting in which the light direction relative to the image axes is set by
the orbit and the time of day, not by gravity.
\section{Test design}
\label{sec:setup}

We ask each model one question. If the same terrain is shown once lit from the top of the image and once lit from the
bottom, does its answer to ``is this raised or sunken?'' flip? Orbital images of Mars and the Moon suit this test, and
aerial images of mountainous Earth terrain extend it to colour photographs.
 Co-registered height models (stereo digital terrain models, DTMs, for Mars and the Moon; a lidar surface model for
Earth) give the true height. Craters, domes and valleys occur in both polarities, so the
correct answer should not depend on how the image is oriented.

\subsection{Stimuli}
\label{sec:data}

\paragraph{Terrain.}
We cut tiles from co-registered orthoimage and height-model pairs (\cref{tab:data}). There are four sets:
\begin{itemize}
  \item \textbf{Mars-1:} three HiRISE~\cite{mcewen2007} sites with DTMs~\cite{kirk2008}, on which the effect was first
  seen. These results are exploratory.
  \item \textbf{Mars-2:} six further HiRISE sites, chosen by a written rule before any result on them. For each of six
  terrain types (dunes, polar layered deposits, a volcano, crater-wall gullies, channels and a fresh crater), we took
  the first DTM by observation number on pages 1--8 of the HiRISE DTM list, excluding the Mars-1 sites.
  \item \textbf{Moon:} six LROC NAC~\cite{robinson2010} DTM sites~\cite{henriksen2017}, chosen by a written rule from
  the text descriptions in the archive index alone, without looking at any image. The keywords were mare, highland,
  rille, dome, scarp and fresh crater. For each, we took the first site in alphabetical order with
  $|\text{latitude}|\le 60^\circ$.
  \item \textbf{Earth:} six $10\times10$\,km blocks of Switzerland, with SWISSIMAGE colour orthophotos~\cite{swissimage}
  at 2\,m and the swissSURFACE3D surface model~\cite{swisssurface3d} averaged to 2\,m. The blocks were drawn in a
  seeded random order and accepted if their central 1\,km height tile had a plane-detrended standard deviation of at
  least 20\,m; only the height model was read for this.
\end{itemize}

The orthoimage is resampled bilinearly onto the DTM grid. Each site is divided into a non-overlapping grid of
$363\times363$ windows. We keep the windows with no missing data whose plane-detrended height, in the central
$256\times256$ pixels, has a standard deviation at or above the site's 60th percentile. From these we sample at most
70 (Mars-1) or 50 (Mars-2, Moon, Earth) with a fixed seed. This gives \NTilesAll planetary tiles from \NSitesAll sites
and \ENTiles Earth tiles from \ENBlocks blocks.

\begin{table}[t]
  \caption{Test sets. The confirmatory sets were selected by a rule written before any result on them.}
  \label{tab:data}
  \centering
  \small
  \setlength{\tabcolsep}{4pt}
  \begin{tabular}{@{}lllrr@{}}
    \toprule
    Set & Role & Sites & Tiles & Height px \\
    \midrule
    Mars-1 & exploratory & 3 HiRISE & \NTilesMarsOld & 1--2\,m \\
    Mars-2 & confirmatory & 6 HiRISE & \NTilesMarsNew & 1--2\,m \\
    Moon & confirmatory & 6 LROC NAC & \NTilesMoon & 2--5\,m \\
    Earth & confirmatory & 6 swisstopo & \ENTiles & 2\,m \\
    \bottomrule
  \end{tabular}
\end{table}

Each tile is rotated about its centre by $0^\circ, 30^\circ, \dots, 330^\circ$. Rotation $0^\circ$ is the native
orientation of the archive product, with north up for most sites. For each rotation, the central $256\times256$ crop
is upsampled to $512\times512$. Planetary tiles are stretched to 8 bits between their 1st and 99th percentiles and
repeated in three channels. Earth tiles are fed as native RGB, without a stretch; their grey, stretched version is a
secondary input. The DTM gets the same rotation, crop and resampling. Crops at opposite
rotations differ by one source pixel (appendices). Rotating a tile changes both where in the image the light
comes from and how the terrain is oriented; \cref{sec:res-tuning} separates the two.

\paragraph{Light direction.}
For every rotated tile we estimate the light azimuth in image coordinates by a least-squares fit
$I \approx c + \mathbf{n}\cdot\mathbf{v}$, where $\mathbf{n}$ are the unit normals of the height model. The azimuth is that
of the horizontal part of $\mathbf{v}$, measured clockwise from the image top. This per-tile fit is the pre-specified
choice. As a later, exploratory check that does not use the DTM, we also take the Sun's direction from the acquisition
metadata. For Mars we use the sub-solar and north azimuths in the HiRISE RDR label of each observation, mapped to the
DTM grid. For the Moon we compute the Sun's position at the image time and site with the NAIF ephemerides. The two
sources agree within {\SunDiffMax}$^\circ$ at every site (median {\SunDiffMedian}$^\circ$). For Earth only the year
of acquisition is published, so the light is always fitted.

\paragraph{Synthetic height fields.}
We also render 500 synthetic height fields (bumps, dimples, craters, domes and random mixtures) with Lambertian shading
under 12 light azimuths, and pair them with a shading-free texture control (appendices).

\subsection{Models}
\label{sec:models}

We test \NModels models from eight families (counting Depth Anything V2 and 3, and Depth Pro and Depth Pro 2,
separately), all with the official checkpoints and inference code (settings in the
appendices): Depth Anything V2 S/B/L~\cite{yang2024da2} (DA2-S/B/L) and Depth Anything 3 S/B/L~\cite{da3}
(DA3-S/B/L); MoGe-2~\cite{wang2025moge2} and MoGe-3 L/g~\cite{moge3}; DPT-Hybrid and DPT-Large~\cite{ranftl2021dpt};
Depth Pro~\cite{bochkovskii2025depthpro} and Depth Pro 2 S/B/L/H~\cite{depthpro2} (DP2-S/B/L/H); Marigold v1
(LCM)~\cite{ke2024marigold} and Marigold V2~\cite{marigold2}; and UniDepth V2 S/B/L~\cite{piccinelli2025unidepthv2}.

The first \NOrig models were named in the Mars-2 test. Depth Pro 2, MoGe-3, Marigold V2 and UniDepth V2 (marked
$^\ddagger$) were added after the Mars-2 results of those \NOrig were known, but before any of them was run, and they
are tested with the same rules. We report both groups separately. VGGT-$\Omega$~\cite{vggtomega}, added after the
Mars-2 and Moon tests were specified, is reported separately and never counted in a test.

Each model's output is turned into a \emph{closeness} map, in which larger values are nearer. Relative inverse depth is
used as is; metric, affine-invariant and log depth are negated. An initial sign error for
Depth Pro, whose output is inverse depth, was corrected; all its results here use the corrected sign, and no overall
conclusion changes (appendices). The map is then resized to $512\times512$.

\subsection{Measurement}
\label{sec:metric}

\paragraph{Relief sign.}
We remove the least-squares plane from the closeness map and compute the Pearson correlation $r$ with the true
height, which is not detrended. The predicted relief has the correct sign if $r>0$. The correlation is invariant to scale and offset, so
relative, affine-invariant and metric models are compared on equal terms. \emph{Relief-sign accuracy} is the share
of tiles with $r>0$.

\paragraph{Paired flip test.}
For each tile we take the rotation whose light azimuth is closest to $0^\circ$ (light from the top) and the one
closest to $180^\circ$ (light from the bottom). Let $b$ be the number of tiles whose sign is correct at the top and
wrong at the bottom, and $c$ the reverse. Without an orientation prior, $b$ and $c$ have the same distribution. We
test $b$ against $c$ with a two-sided binomial test. The comparison is paired on the same terrain and the same model,
so differences in difficulty between tiles cancel out. The \emph{net flip rate} $(b-c)/n$ equals the relief-sign
accuracy with the light from the top minus the accuracy with the light from the bottom. The \emph{gross flip rate}
$(b+c)/n$ counts the flips in either direction.

\paragraph{Fix.}
If a model expects light from above, rotating the image so that the light does come from above should help. We
measure this with the Sun's direction from the metadata, which is available at test time. We compare the top-lit
accuracy with the accuracy in the native orientation and with the mean over all 12 rotations, \ie a random orientation.
For Earth, where the Sun's direction is not published, we also measure a plain $180^\circ$ rotation of the north-up
image.

\subsection{Pre-specified tests}
\label{sec:prereg}

For each confirmatory test, the stimuli, metric and decision rules were recorded in a dated project log before the corresponding
results were obtained. An
English transcription, with times, is released with the code (appendices). The tests were not registered
with an external registry. The synthetic pilot failed its own criterion (a
relief-sign accuracy of at least 80\% with light from the top and at most 30\% from the bottom): no model reached it,
and its rule was then to stop. We continued with a new metric, the paired count, chosen after this pilot. We therefore
treat the synthetic and Mars-1 results as \emph{exploratory}. Five confirmatory tests were fixed in advance:
\begin{itemize}
  \item \textbf{Mars-2.} A model is \emph{confirmed} if $p<0.01$ with $b>c$, and $b>c$ in at least 4 of the 6 sites.
  The finding replicates if at least 5 of the 7 models that showed the effect on Mars-1 at the time (DA2-S/B/L, DA3-S/B/L
and MoGe-2) are confirmed.
  This was a low-risk test, since those seven had very small $p$ on Mars-1.
  \item \textbf{Moon.} The same per-model rule. The finding transfers if at least 70\% of the Mars-2-confirmed models
  are also confirmed on the Moon.
  \item \textbf{Earth.} Specified after the planetary results, before any Earth tile was cut: the same per-model rule
  on the six blocks, and the same 70\% rule, on the native RGB input.
  \item \textbf{Relighting.} Specified after all real-image results, before any render: the same rules on renders of
  the true terrain of the \RNTiles tiles in which only the light moves (\cref{sec:res-tuning}), decided on the
  Mars-2 renders; Moon and Earth renders are secondary.
  \item \textbf{Training light.} Specified after all results above, before any network was trained. DA2-S is fine-tuned
  under light from the top, the bottom or all directions, with five seeds each. The training light \emph{sets the
  direction} if all Top networks are confirmed and all Bottom networks are confirmed in reverse ($c>b$). Varied light
  \emph{removes the prior} if, for at least four All networks, the 95\% interval of the net flip rate lies within
  $\pm0.15$. The Mars-2 renders decide; the Mars-2 images are decided separately, and the other sets are secondary.
  DPT-Hybrid was to follow only if the first rule held; a U-Net trained from random weights is the control. The priors of both released models were already known.
\end{itemize}
The binomial test treats tiles as independent, but tiles from one site share the Sun, the sensor and the terrain type.
We therefore add an exact sign-flip test over sites, a cluster bootstrap and a correction for the 21 models; for Mars-2
and the Moon these are exploratory checks, for Earth the site test and the correction were specified in advance as
secondary analyses. A further pre-specified test, of an image-centre prior, was not confirmed (\NCentreAgree of \NCentreElig models
agree, against a rule of 15); it is reported in the appendices.
\section{Results}
\label{sec:results}

\begin{table*}[t]
  \caption{Paired flip counts $b/c$ for every model and test set: $b$ = tiles whose relief sign is correct with the
  light from the top and wrong with the light from the bottom; $c$ = the reverse. \cmark/\xmark: confirmed or not by
  the pre-specified rule ($p<0.01$, $b>c$, and $b>c$ in at least 4 of 6 sites or blocks). Synthetic and Mars-1 are exploratory.
  Counts use the light fitted per tile. Earth: six Swiss blocks, native RGB. Accuracy: relief-sign accuracy with the Sun at the top (direction from the
  metadata; for Earth, fitted to the surface model), in the native orientation (north up for Earth), and averaged over
  the 12 rotations. $^\ast$Depth Pro: 100 synthetic images. $^\ddagger$Added after the Mars-2 results of
  the first 11 models, before being run. $^\dagger$Added after the planetary pre-specified tests; never counted in any test.}
  \label{tab:main}
  \centering
  \small
  \setlength{\tabcolsep}{4.5pt}
  \begin{tabular}{@{}lrrrrrccc@{}}
\toprule
& \multicolumn{5}{c}{Paired flips $b/c$} & \multicolumn{3}{c}{Relief-sign accuracy (\%): top / native / mean} \\
\cmidrule(lr){2-6}\cmidrule(l){7-9}
Model & Synthetic & Mars-1 & Mars-2 & Moon & Earth & Mars-2 & Moon & Earth \\
\midrule
DA2-S & 59/1 & 80/9 & 176/4\,\cmark & 128/8\,\cmark & 86/8\,\cmark & 74 / 57 / 48 & 66 / 45 / 44 & 93 / 70 / 84 \\
DA2-B & 179/0 & 76/10 & 109/12\,\cmark & 115/9\,\cmark & 21/5\,\cmark & 78 / 60 / 59 & 52 / 33 / 34 & 97 / 93 / 95 \\
DA2-L & 202/1 & 43/7 & 80/11\,\cmark & 93/5\,\cmark & 16/2\,\xmark & 74 / 67 / 63 & 49 / 28 / 29 & 98 / 94 / 97 \\
DA3-S & 177/3 & 48/20 & 76/34\,\cmark & 65/21\,\cmark & 119/24\,\cmark & 55 / 48 / 47 & 58 / 53 / 48 & 73 / 44 / 55 \\
DA3-B & 156/126 & 63/14 & 86/32\,\cmark & 67/19\,\cmark & 116/32\,\cmark & 59 / 54 / 52 & 67 / 56 / 54 & 71 / 49 / 55 \\
DA3-L & 81/118 & 63/8 & 100/28\,\cmark & 77/30\,\cmark & 89/23\,\cmark & 67 / 63 / 56 & 63 / 47 / 50 & 71 / 50 / 57 \\
MoGe-2 & 203/2 & 36/8 & 65/12\,\cmark & 37/13\,\cmark & 16/5\,\xmark & 69 / 62 / 58 & 33 / 37 / 35 & 98 / 95 / 96 \\
MoGe-3 L$^\ddagger$ & 296/1 & 19/17 & 49/32\,\xmark & 40/15\,\cmark & 12/3\,\xmark & 62 / 64 / 58 & 35 / 37 / 37 & 98 / 96 / 97 \\
MoGe-3 g$^\ddagger$ & 420/5 & 68/4 & 142/13\,\cmark & 116/9\,\cmark & 9/4\,\xmark & 86 / 76 / 67 & 56 / 29 / 31 & 98 / 97 / 98 \\
DPT-Hybrid & 141/4 & 83/6 & 139/15\,\cmark & 88/37\,\cmark & 86/34\,\cmark & 75 / 66 / 55 & 63 / 50 / 50 & 72 / 53 / 62 \\
DPT-Large & 137/18 & 88/11 & 148/19\,\cmark & 91/19\,\cmark & 96/28\,\cmark & 77 / 60 / 51 & 63 / 47 / 46 & 77 / 60 / 67 \\
Depth Pro & 18/1$^\ast$ & 31/21 & 60/45\,\xmark & 32/56\,\xmark & 31/13\,\cmark & 63 / 58 / 61 & 36 / 38 / 42 & 91 / 82 / 87 \\
DP2-S$^\ddagger$ & 17/2 & 27/27 & 57/39\,\xmark & 41/41\,\xmark & 104/35\,\cmark & 52 / 53 / 48 & 44 / 48 / 44 & 62 / 37 / 52 \\
DP2-B$^\ddagger$ & 19/113 & 28/28 & 53/51\,\xmark & 40/45\,\xmark & 57/32\,\xmark & 55 / 51 / 52 & 38 / 34 / 37 & 69 / 59 / 64 \\
DP2-L$^\ddagger$ & 61/21 & 44/14 & 73/10\,\cmark & 39/13\,\cmark & 121/13\,\cmark & 67 / 57 / 53 & 50 / 46 / 46 & 89 / 57 / 76 \\
DP2-H$^\ddagger$ & 24/17 & 87/0 & 129/11\,\cmark & 129/6\,\cmark & 54/9\,\cmark & 68 / 60 / 48 & 74 / 49 / 48 & 93 / 77 / 88 \\
Marigold v1 (LCM) & 36/18 & 59/7 & 100/10\,\cmark & 42/26\,\xmark & 33/40\,\xmark & 58 / 48 / 44 & 40 / 41 / 38 & 53 / 60 / 55 \\
Marigold V2$^\ddagger$ & 97/30 & 85/10 & 157/18\,\cmark & 51/36\,\xmark & 92/37\,\cmark & 76 / 58 / 53 & 50 / 58 / 51 & 70 / 49 / 62 \\
UniDepth V2 S$^\ddagger$ & 51/56 & 44/10 & 74/17\,\cmark & 36/25\,\xmark & 103/12\,\cmark & 60 / 60 / 55 & 47 / 48 / 46 & 90 / 62 / 78 \\
UniDepth V2 B$^\ddagger$ & 10/119 & 52/6 & 102/10\,\cmark & 34/15\,\cmark & 45/3\,\cmark & 74 / 61 / 58 & 47 / 45 / 46 & 96 / 88 / 91 \\
UniDepth V2 L$^\ddagger$ & 4/17 & 38/23 & 83/13\,\cmark & 46/19\,\cmark & 13/4\,\xmark & 79 / 72 / 67 & 32 / 36 / 33 & 98 / 94 / 97 \\
\midrule
VGGT-$\Omega$ 1B$^\dagger$ & 139/3 & 76/4 & 125/9\,\cmark & 71/10\,\cmark & 26/7\,\cmark & 76 / 65 / 60 & 63 / 54 / 50 & 96 / 89 / 94 \\
\bottomrule
\end{tabular}
\end{table*}

\begin{figure*}[t]
  \centering
  \includegraphics[width=0.82\linewidth]{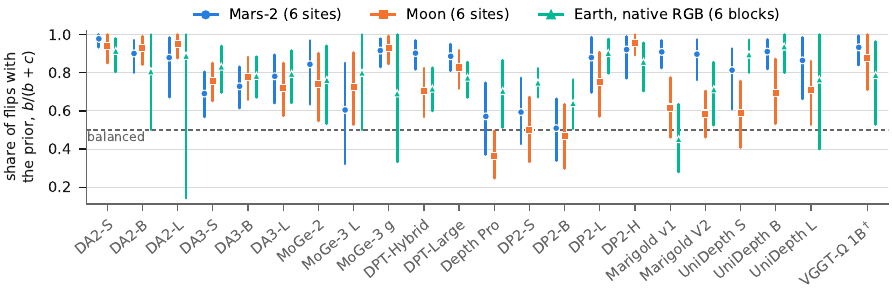}
  \caption{Effect size for every model on the three confirmatory sets: the share of flips that go in the
  light-from-above direction, $b/(b+c)$, with a 95\% two-stage cluster-bootstrap interval (sites or blocks, then tiles
  within them; 5000 resamples). 0.5 means equal flips in both directions. Earth uses the native RGB input. Intervals are wide where few tiles flip. $^\dagger$Reported separately.}
  \label{fig:share}
\end{figure*}

\subsection{Confirmatory test on six new Mars sites}
\label{sec:res-mars}

\Cref{tab:main} gives the counts. On Mars-2, \NConfMarsNew of the \NModels models are confirmed: \NOrigConfMars of
the \NOrig models named in the test and \NAddedConfMars of the \NAdded added later. All seven
models named in the overall rule are confirmed, so the finding replicates. The models that are not confirmed are
\NotConfMarsNew. The prior is strong in several models: DA2-S has $b/c=\bc{da2s}{mn}$ and DP2-H \bc{dp2h}{mn}. Among tiles with clearly
signed relief ($|r|>0.2$ in both orientations) the flips go almost only one way (\bc{da2s}{cfmn} for DA2-S,
\bc{dp2h}{cfmn} for DP2-H).

The conclusion does not rest on treating tiles as independent, nor on one site (appendices). An exact site-level
sign-flip test gives $p\le\PermMarsMax$ for every confirmed model on Mars-2 (the smallest possible value is
\PermMarsMin), all \NConfMarsNewHolm confirmations survive a Holm correction over the 21 models, and all \NConfMarsNew stay
confirmed if any one site is left out (post hoc).

\subsection{Transfer to the Moon}
\label{sec:res-moon}

\begin{table}[t]
  \caption{How the confirmatory decisions change under stricter or alternative analyses. The Moon and Earth transfers
  need 70\% of the Mars-2-confirmed models. Only the first row is a pre-specified decision; for Earth, Holm was a
  pre-specified secondary analysis. Earth has no metadata light. $^\ast$Post hoc: range over leaving out each site or
  block in turn, with the same rule on the other five.}
  \label{tab:sens}
  \centering
  \small
  \setlength{\tabcolsep}{4pt}
  \begin{tabular}{@{}lrrr@{}}
\toprule
Analysis & Mars-2 & Moon & Earth \\
\midrule
Pre-specified rule & 17/21 & 14/17 (82\%) & 12/17 (71\%) \\
Holm, 21 models & 17/21 & 13/17 (76\%) & 11/17 (65\%) \\
Bonferroni, 21 models & 17/21 & 11/17 (65\%) & 11/17 (65\%) \\
Sun from metadata & 17/21 & 12/17 (71\%) & --- \\
11 models named first & 10/11 & 9/10 (90\%) & 7/10 (70\%) \\
One site left out$^\ast$ & 17--19/21 & 11--14/17 & 11--12/17 \\
\bottomrule
\end{tabular}
\end{table}

Lunar images differ from Martian ones. There is no atmosphere, so shadows are hard, and the surface is covered with
small craters. Of the \NDenMoon models confirmed on Mars-2, \NConfMoon (\PctMoon\%) are also confirmed on the Moon,
above the pre-specified 70\%. The finding therefore transfers, but with a thinner margin than on Mars
(\cref{tab:sens}). It still holds after a Holm correction (\PctMoonHolm\%) or with the metadata light direction
(\PctMoonMeta\%). It does not hold under the stricter Bonferroni correction (\PctMoonBonf\%). With one site left out (post hoc),
\PLosoMoonMin to \PLosoMoonMax models transfer, and the 70\% is met in \PLosoMoonPass of 6 cases. The three models below the rule on the Moon
are \LostOnMoon. Their counts still point the expected way, and on renders of the same lunar terrain all
\RNMoonMissConf are confirmed (\cref{sec:res-tuning}), which suggests that the thinner margin comes from the lunar images rather
than an absent prior.

\subsection{Transfer to aerial images of Earth}
\label{sec:res-earth}

The Swiss tiles are in colour, the light is softer, and vegetation and buildings add their own shading. Of the
\NDenMoon models confirmed on Mars-2, \ENConfRGB (\EShareRGB\%) are also confirmed on Earth, which meets the
pre-specified 70\% by a single model (\cref{tab:main}). With the pre-specified Holm correction over the 21 models, \ENHolm remain
(\EShareHolm\%), below the rule (\cref{tab:sens}). The margin is as thin across blocks: with one block left out (post
hoc), \PLosoEarthMin or \PLosoEarthMax models transfer, and the rule is met in only \PLosoEarthPass of 6 cases. Secondary analyses (one light
direction per block, grey input, block-level test) are in the appendices. Four of the five models that fail are among the most accurate on these
images: DA2-L, MoGe-2, MoGe-3\,g and UniDepth V2\,L reach at least \ETopCeil\% top-lit accuracy, so few tiles are left
to flip. Their counts still point the expected way. The fifth, Marigold v1, shows no preference (\ebc{marigold}{rgb}). On renders of the same surface model, without colour or
texture, \REarthMissConf are confirmed (Marigold v1 \RbcMarigoldEarth). \RNotEarth are not: they recover
\RTopEarthNotMin--\RTopEarthNotMax\% of these renders lit from the top and nearly as many lit from the bottom, which
suggests that here they use cues other than shading direction.

As effect sizes (\cref{fig:share}; descriptive), the median share of flips with the prior is \ShareMedMars,
\ShareMedMoon and \ShareMedEarth on Mars-2, Moon and Earth; its interval lies above 0.5 for \NCIAboveMars,
\NCIAboveMoon and \NCIAboveEarth of the 21 models, and below 0.5 only for Depth Pro on the Moon (upper bound \DPMoonHi).

\subsection{The directional bias follows the light}
\label{sec:res-tuning}

\begin{figure*}[t]
  \centering
  \includegraphics[width=0.82\linewidth]{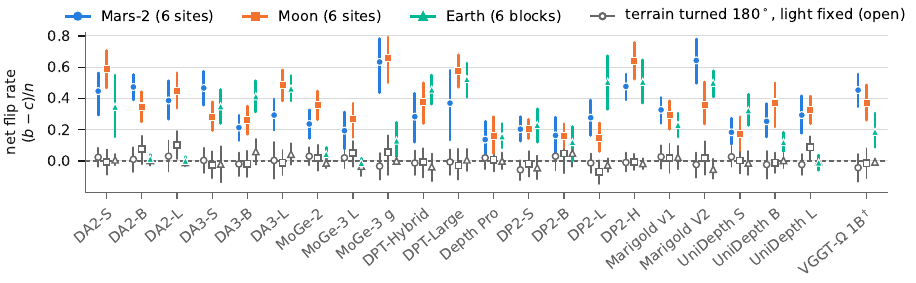}
  \caption{Relighting control. Net flip rate $(b-c)/n$ on renders of the true height models, with 95\% two-stage
  cluster-bootstrap intervals. Filled: the light moves from the top to the bottom of the image and the terrain is
  fixed. Open: the terrain is turned by $180^\circ$ and the light stays at the top. Moving the light flips the relief
  mostly in the direction of the prior; turning the terrain flips it about equally in both directions, so its net rate is
  near zero although many tiles flip. $^\dagger$Reported separately.}
  \label{fig:relight}
\end{figure*}

\paragraph{Moving only the light.} Rotating an image by $180^\circ$ turns the terrain as well as the light. To separate the
two, we rendered the true height model of every confirmatory tile with the Lambertian
shading of our synthetic probe (light elevation $45^\circ$, uniform albedo, no texture) and moved only the light; as a
control, the terrain was turned by $180^\circ$ under a light from the top (pre-specified, \cref{sec:prereg}). On the
Mars-2 renders all \RNDen Mars-2-confirmed models are confirmed (\RNHolmMars with the correction for
21 models), on the Moon renders \RNConfMoon and on the Earth renders \RNConfEarth. Turning the
terrain also flips the sign of many tiles: the median gross flip rate of the 21 models is \PGeoGrossMars\% on Mars-2,
\PGeoGrossMoon\% on the Moon and \PGeoGrossEarth\% on Earth, against \PLightGrossMars, \PLightGrossMoon and
\PLightGrossEarth\% when the light moves (post hoc). But these flips go about equally in both directions. For the
models confirmed on Mars-2 and on the renders of a set (\RNLightGeoAll cases over the three sets), the net rate stays within
$\pm$\RGeoMaxAbs, with an interval containing zero in \RNGeoCIZero, against \RLightMinMars to \RLightMaxMars on
Mars-2 when the light moves (\cref{fig:relight}).

\paragraph{Tuning.} On the real images, a cosine fit of accuracy against the light azimuth from the metadata, over all
12 rotations, peaks within {\TuneDevMars}$^\circ$ of the image top for every model confirmed on Mars-2, and within
{\TuneDevMoon}$^\circ$ on the Moon for those confirmed on both sets; on Earth, with the fitted light, within
{\ETuneMax}$^\circ$ for the confirmed models (appendices). Unlike the human prior, the peaks show no consistent left bias (among confirmed models, \NTuneLeftmn left and
\NTuneRightmn right of the top on Mars-2, \NTuneLeftmm and \NTuneRightmm on the Moon).

\subsection{How much it matters, and the rotation fix}
\label{sec:res-fix}

\Cref{tab:main} also gives absolute accuracies, and they temper the picture. On Mars-2, top-lit accuracy reaches
\TopMetaMaxmn\%. On the Moon it stays below 50\% for \NTopBelowHalfmm of the 21 models even when the Sun is at the top,
and reaches at most \TopMetaMaxmm\%. The light prior is therefore not the only source of error: on the Moon, many models invert the relief whatever
the light direction.

Rotating the input so that the Sun, known from the metadata, is at the top raises accuracy
over the native orientation by up to \GainNativeMaxmn points on Mars-2 and \GainNativeMaxmm on the Moon. Over a random
orientation the gain is up to \GainMeanMaxmn and \GainMeanMaxmm points. For some models, including some with a prior on the Moon, the rotation costs a few points (down to
\GainNativeMinmn and \GainNativeMinmm), so whether to rotate should depend on the model. No decision rule was set for the
fix, so all fix results are exploratory.

On Earth, orthophotos and maps are shown north up, and at Swiss latitudes the Sun is in the
south: the fitted light of the native tiles averages {\ENativeAz}$^\circ$ (resultant length \ENativeR), near the
bottom of the image. North up, \ENBelowMean of the 21 models are less accurate than on
average over the 12 rotations (post hoc). Cartographers know the human version as the relief inversion effect and light shaded relief
maps from the upper part of the map to avoid it~\cite{biland2017relief}. Rotating the tiles so that the light is at
the top raises accuracy for \ENGainPos of the 21 models (appendices). A plain $180^\circ$ rotation, which
needs no estimate of the light and which we analysed only after seeing these results, does as well: up to \EGainOneEighty points (\EGainOneEightyModel), with a gain for
\ENGainOneEightyPos of the 21 models. The gain is not just weak correlations crossing zero: the mean correlation with the true
height rises for all \PRotRPos models (median change \PRotRMed; only \PRotRMin for Marigold v1, whose accuracy does
not rise), and for \EGainOneEightyModel from \PDPrNat to \PDPrRot, rising on \PDPBetter of 300 tiles
and in every block.

\subsection{How strongly the prior shows is model-specific}
\label{sec:res-models}

On real images the strength of the prior has no consistent relation to size (exploratory). On Mars-2 only the
two large versions of Depth Pro 2 and only g of MoGe-3 are confirmed, while in Depth Anything V2 the net flip rate falls
with size (\cref{tab:main}). Depth Pro falls short on Mars-2, reverses on the Moon and is confirmed on Earth. On renders with shading alone, however, all \RNConfAllMars models are
confirmed on Mars-2 and the Moon, these included.
Perhaps the models share the prior but differ in how much they rely on shading in real images (exploratory).

\paragraph{Synthetic shapes are a weak probe.}
\label{sec:res-synthetic}
Rendered height fields predict the behaviour on real terrain only weakly: over the \NModels models, the Spearman
correlation between synthetic and real net flip rates is \RhoSynReal (95\% CI \CISynReal; $p=\PSynReal$), and many
models answer them by shape type rather than by shading (appendices). The same shading of the true
terrain tracks the real images of the same set more closely (exploratory; Spearman \RRhoMars, \RRhoMoon and
\RRhoEarth on Mars-2, Moon and Earth, against \PSynMars, \PSynMoon and \PSynEarth). The difference is not
resolved on the Moon (post hoc; appendices).

\subsection{Training light sets the prior's direction}
\label{sec:res-training}

\begin{table}[t]
  \caption{Training light: net flip rate $(b-c)/n$, range over five seeds, and networks that meet their rule (Top:
  confirmed; Bottom: confirmed in reverse; All: 95\% interval within $\pm0.15$).}
  \label{tab:training}
  \centering
  \footnotesize
  \setlength{\tabcolsep}{2.5pt}\renewcommand{\arraystretch}{0.92}
  \begin{tabular}{@{}llcccc@{}}
\toprule
& & \multicolumn{2}{c}{Mars-2 renders} & \multicolumn{2}{c}{Mars-2 images} \\
\cmidrule(lr){3-4}\cmidrule(l){5-6}
Model & Light & net rate & rule & net rate & rule \\
\midrule
DA2-S & released & $+0.45$ & -- & $+0.57$ & -- \\
& Top & $+1.00$ & 5/5 & $+0.80$ to $+0.85$ & 5/5 \\
& Bottom & $-1.00$ to $-0.99$ & 5/5 & $-0.82$ to $-0.77$ & 5/5 \\
& All & $-0.27$ to $+0.23$ & 0/5 & $-0.17$ to $-0.01$ & 4/5 \\
\midrule
DPT-Hybrid & released & $+0.28$ & -- & $+0.41$ & -- \\
& Top & $+0.96$ to $+0.98$ & 5/5 & $+0.83$ to $+0.85$ & 5/5 \\
& Bottom & $-0.99$ to $-0.97$ & 5/5 & $-0.85$ to $-0.83$ & 5/5 \\
& All & $+0.10$ to $+0.19$ & 0/5 & $+0.02$ to $+0.09$ & 1/5 \\
\midrule
U-Net & Top & $+0.97$ to $+0.98$ & 5/5 & $+0.79$ to $+0.82$ & 5/5 \\
& Bottom & $-1.00$ to $-0.99$ & 5/5 & $-0.85$ to $-0.77$ & 5/5 \\
& All & $-0.11$ to $+0.14$ & 1/5 & $-0.02$ to $+0.08$ & 5/5 \\
\bottomrule
\end{tabular}
\end{table}

According to the papers and released code (appendices), training images are mostly upright and are augmented
by cropping, resizing and horizontal
flipping~\cite{yang2024da1,ranftl2022midas,ranftl2021dpt,ke2024marigold,wang2025moge}; none mentions vertical flips or
$180^\circ$ rotations for the tested checkpoints. This would keep the up--down asymmetry of upright photographs and
remove the left--right one, in line with the missing left bias (\cref{sec:res-tuning}). To test whether training light
can set the prior, we fine-tuned DA2-S and DPT-Hybrid, and trained a U-Net from random weights, on renders of 2000 windows of Swiss bare-earth
terrain, disjoint from the Earth test blocks (pre-specified, \cref{sec:prereg}). The terrain is turned by a random angle
before rendering, so only the light has a preferred direction. Only the light azimuth differs
between conditions: within $60^\circ$ of the image top (Top) or bottom (Bottom), or uniform (All).

The training light sets the direction in all three (\cref{tab:training}). On the Mars-2 renders all 15 Top networks are
confirmed (net flip rate at least \TTopMin) and all 15 Bottom networks are confirmed in reverse (at most \TBottomMax). The
same directional pattern holds on the other five sets.

Varied light does not meet our rule for removing the prior on the Mars-2 renders: only \TZeroRenU of the 15 All networks, a U-Net, is within the interval. For
DPT-Hybrid the prior is weaker than in the released model, but all five networks still show it; for DA2-S and the U-Net the
remaining bias differs in direction between seeds. On the Mars-2 images DA2-S and the U-Net meet the rule and
DPT-Hybrid does not. On the Earth renders, which resemble the training terrain, all 15 networks meet the
criterion, with an accuracy of at least \TEarthAccMin\% under either light (secondary). On the Moon renders the All networks recover at most \TMoonAccMax\% of the tiles under either
light, so a small net rate there does not show that the prior was removed.
Training light is thus sufficient to set the direction of the prior; how the released models acquired theirs stays open.
\section{Limitations and conclusion}
\label{sec:conclusion}

\paragraph{Limitations.}
\begin{itemize}
  \item \emph{Domain.} Most tiles are grey-level orbital images, on which several models are weak, especially on the
  Moon. The Earth test covers one country and mostly mountainous terrain, and passes its rule by one model. Whether
  the prior affects rotated natural photographs, or other domains without an ``up'' such as microscopy, is
  open.
  \item \emph{Statistics.} The pre-specified tests count tiles. Site-level tests support the Mars-2 result, but with
  six sites per set they are coarse. Models of one family are not independent. The Moon and Earth transfers are sensitive to the analysis choices and to single
  sites (\cref{tab:sens}).
  \item \emph{Light direction.} The per-tile light fit is noisy; the metadata check agrees, with a smaller Moon
  margin, but is not possible on Earth. The relighting control needs no light fit, but its
  renders lack texture, albedo variation and cast shadows.
  \item \emph{Training experiment.} It trains two released models and a small U-Net on shading-only renders of one country.
  \item \emph{Pre-specification.} The tests were specified in a dated project log, not an external registry
  (\cref{sec:prereg}). Ten of the 21 models were added after the first Mars-2 results, though before they were run. One
  logged interim look at some Earth results preceded the final analysis.
\end{itemize}

\paragraph{Conclusion.}
On renders of Martian and lunar terrain with shading alone, all \NModels tested models show a
directional shading bias consistent with a light-from-above prior, and most do so on real images. The direction of the bias follows the light, not the orientation of the terrain. The bias holds on new Mars sites
chosen in advance and transfers, more weakly, to the Moon and to colour aerial images of Earth. On north-up Swiss
orthophotos it works against the user, and a $180^\circ$ rotation recovers much of the loss. Training under light from the bottom reverses the bias in two fine-tuned models
and gives a U-Net the reversed bias, so training light can set its direction. Its strength differs between models, and synthetic shapes do not reliably predict it, so it needs testing on real target images.
\paragraph{Code and data availability.}
The code and the per-image results are available at \url{https://github.com/mehran-tarif/light-from-above-depth} and
archived (version 1.1.0) at \url{https://doi.org/10.5281/zenodo.25720138}. The planetary test tiles are available at
\url{https://doi.org/10.5281/zenodo.25573291}.

\paragraph{Acknowledgements.}
This work has been funded by the Italian Space Agency with the project ``An Open, Efficient, and Customizable Pipeline
for the Automated Processing of Remote Sensed Data for Computational Agroecology'', and by Regione del Veneto under PR
FESR 2021--2027, Action 1.1.1, in the context of the project ``Vitivolution: Lo Sviluppo di Soluzioni Innovative per
l'Evoluzione del Sistema Vitivinicolo Veneto'' (ID 24279\_001703\_04499230235). The funders had no role in the study.
Credits for the images, height models and depth models are in \cref{sec:s-credits}.
\clearpage
\appendix
\twocolumn[{\centering\Large\textbf{Supplementary material}\par\vspace{1em}}]
\section{Pre-specified tests and the pilot}
\label{sec:s-prereg}

The released specifications (\texttt{PREREGISTRATION.md} and one file each for the Earth, relighting and training-light tests)
are English transcriptions of the project logs. For each test they give the stimuli, the metric and the decision rule, with
the time of writing, and list every deviation. In order:
\begin{enumerate}
  \item a synthetic pilot;
  \item a closed list of experiments;
  \item the Mars-2 replication;
  \item the addition of Depth Pro 2, then of MoGe-3, Marigold V2 and UniDepth V2, each fixed before any of these
  models was run;
  \item the Moon;
  \item the centre test (\cref{sec:s-centre});
  \item VGGT-$\Omega$, added after all of them;
  \item a correction of the Depth Pro output sign (below);
  \item the Earth test, with its own advance specification and dated log (\cref{sec:s-earth});
  \item the relighting control, with its own advance specification, written before its pilot (\cref{sec:s-relight});
  \item the training-light experiment, with its own advance specification (\cref{sec:s-training-light}).
\end{enumerate}
No pre-specified test was dropped. The Moon, centre, Earth,
relighting and training-light tests were not in the original
closed list (item 2); each was added later and specified before any of its results were obtained. The relighting and
training-light tests reuse tiles whose real-image results were already known.

\paragraph{Correction: Depth Pro sign.}
Depth Pro returns inverse depth; an initial sign error was corrected in the stored scores. The correction is exact,
because negating the predicted map only flips the sign of its correlation. The original files are also released. Depth Pro is confirmed on neither Mars-2 nor the Moon, before
or after. On Earth it is confirmed only with the corrected sign (\ebc{depthpro}{rgb}, \EDPBlocks of six blocks; before,
\EDPOldbc), but it is outside the \RNDen models of the transfer rule, so the outcome there is the same. The Depth Pro rows and the across-model correlations in this paper use
the corrected values.

\paragraph{The pilot failed its criterion.}
The pilot used the synthetic height fields of the main text and five models. It required, for at least three models,
a relief-sign accuracy of at least 80\% with light from the top and at most 30\% with light from the bottom.
No model met it (\cref{tab:s-pilot}), so the pre-specified decision was to stop. The second condition, a
texture-control accuracy varying by less than 10 points over the light angles, held for all five models. A concavity bias in the
pilot models contributes to the failure: they mostly see isolated bumps as dimples (at most \BumpPilotMax\% called raised with
light from the top). This is not true of every model: DPT-Large calls all bumps raised (\cref{sec:s-synthetic}). The
paired flip count, in which such a bias favours neither direction, was chosen after the pilot, so the
synthetic and Mars-1 results are exploratory, and only Mars-2, the Moon, Earth, the relighting control and the training-light
experiment are confirmatory.

\begin{table}[h]
  \caption{Pilot: relief-sign accuracy on the synthetic height fields with the light from the top
  and from the bottom. Marigold was run on the first 100 images in the pilot. Ctrl.\ range: spread, in points, of
  the texture-control accuracy over the 12 light angles (second condition of the rule: below 10).}
  \label{tab:s-pilot}
  \centering\small\setlength{\tabcolsep}{4pt}
  \begin{tabular}{@{}lrrrr@{}}
\toprule
Model & images & top (\%) & bottom (\%) & ctrl.~range \\
\midrule
DA2-S & 500 & 58 & 46 & 1 \\
DA2-B & 500 & 69 & 33 & 1 \\
DA2-L & 500 & 72 & 31 & 1 \\
MoGe-2 & 500 & 71 & 31 & 6 \\
Marigold v1 (LCM) & 100 & 49 & 47 & 4 \\
\bottomrule
\end{tabular}
\end{table}

\section{Model settings}
\label{sec:s-settings}

\Cref{tab:s-settings} lists the checkpoints. All models were run with the authors' inference code on single images.
Exceptions to the defaults:
\begin{itemize}
  \item MoGe was run in float32 without its validity mask, so that every pixel has a prediction.
  \item Depth Pro 2 and VGGT-$\Omega$ were run in float32 on the Mac. The mixed-precision path of VGGT-$\Omega$ is
  CUDA-only.
  \item Marigold v1 used one denoising step and one ensemble member with a fixed seed.
  \item Marigold V2 was run through the authors' batch script on lossless PNG copies of exactly the images the other
  models received, matched by SHA-1.
\end{itemize}
Every output is resized to $512\times512$ before scoring. Inputs on the two machines were checked by SHA-1 to be
identical.

\begin{table*}[t]
  \caption{Checkpoints, output type, conversion to closeness (larger is nearer) and machine. $^\dagger$Added after the planetary pre-specified tests.}
  \label{tab:s-settings}
  \centering\small\setlength{\tabcolsep}{4pt}
  \begin{tabular}{@{}l>{\raggedright\arraybackslash}p{0.40\linewidth}lll@{}}
\toprule
Models & Checkpoint & Output & To closeness & Machine \\
\midrule
DA2-S/B/L & \texttt{\scriptsize depth-anything/\allowbreak Depth-Anything-V2-\{Small,\allowbreak Base,\allowbreak Large\}-hf} & rel.~inverse depth & as is & Mac (MPS) \\
DA3-S/B/L & \texttt{\scriptsize depth-anything/\allowbreak DA3-\{SMALL,\allowbreak BASE,\allowbreak LARGE\}} & depth & negated & Mac (MPS) \\
MoGe-2 & \texttt{\scriptsize microsoft/\allowbreak moge-2-vitl-normal} & metric depth & negated & Mac (MPS) \\
MoGe-3 L/g & \texttt{\scriptsize microsoft/\allowbreak moge-3-vit\{l,\allowbreak g\}} & metric depth & negated & GPU server (CUDA) \\
DPT-Hybrid/Large & \texttt{\scriptsize Intel/\allowbreak dpt-hybrid-midas,\allowbreak  Intel/\allowbreak dpt-large} & rel.~inverse depth & as is & Mac (MPS) \\
Depth Pro & \texttt{\scriptsize apple/\allowbreak DepthPro-hf} & inverse depth & as is & Mac (MPS) \\
DP2-S/B/L/H & \texttt{\scriptsize apple/\allowbreak DepthPro2-\{S,\allowbreak B,\allowbreak L,\allowbreak H\} + DepthPro2-focal} & metric depth & negated & Mac (MPS) \\
Marigold v1 (LCM) & \texttt{\scriptsize prs-eth/\allowbreak marigold-depth-lcm-v1-0 (1 step,\allowbreak  1 sample)} & affine-inv.~depth & negated & Mac (MPS) \\
Marigold V2 & \texttt{\scriptsize huawei-bayerlab/\allowbreak marigold-v2-0,\allowbreak  depth/\allowbreak Log-stage2} & log depth & negated & GPU server (CUDA) \\
UniDepth V2 S/B/L & \texttt{\scriptsize lpiccinelli/\allowbreak unidepth-v2-vit\{s,\allowbreak b,\allowbreak l\}14} & metric depth & negated & GPU server (CUDA) \\
VGGT-$\Omega$ 1B$^\dagger$ & \texttt{\scriptsize facebook/\allowbreak VGGT-Omega,\allowbreak  vggt\_omega\_1b\_512.pt} & depth & negated & Mac (MPS) \\
\bottomrule
\end{tabular}
\end{table*}

\paragraph{Agreement between the two machines.}
DA2-S and MoGe-2 were also run on the GPU server, on the first 50 Mars-2 tiles in all 12 rotations. The correlations
agree with the Mac to within $3\cdot10^{-4}$ and every sign is the same (\cref{tab:s-crosscheck}).

\begin{table}[h]
  \caption{Mac (MPS) against GPU server (CUDA): same tiles, same rotations, same code.}
  \label{tab:s-crosscheck}
  \centering\small
  \begin{tabular}{@{}lrrr@{}}
\toprule
Model & rows & max $|\Delta r|$ & same sign (\%) \\
\midrule
DA2-S & 600 & 0.0003 & 100 \\
MoGe-2 & 600 & 0.0003 & 100 \\
\bottomrule
\end{tabular}
\end{table}

\section{Training augmentation of the tested models}
\label{sec:s-training}

\Cref{tab:s-training} summarises what each family's paper (P) or released training code (C) says about geometric
augmentation and training data, as read for the discussion in the main text. ``Not stated'' means that neither the
paper nor released code says it; several families release no training code. This is a reading of the literature, not
a test.

\begin{table*}[t]
  \caption{Geometric augmentation and training images of the tested families. P: stated in the paper; C: in the
  released training code. For the drone, aerial and city-scale sets, no paper says which camera or split was used.}
  \label{tab:s-training}
  \centering
  \footnotesize
  \setlength{\tabcolsep}{3pt}
  \begin{tabular}{@{}p{2.6cm}p{4.4cm}p{3.6cm}p{6.2cm}@{}}
    \toprule
    Family & Geometric augmentation & Vertical flip / rotation & Training images \\
    \midrule
    Depth Anything V2~\cite{yang2024da2,yang2024da1} & crop; horizontal flip (V1, P) & not stated & synthetic renders and pseudo-labelled web photos; upright \\
    Depth Anything 3~\cite{da3} & not stated & $90^\circ/270^\circ$ only for the metric model (not tested) & synthetic and real multi-view; teacher data include a city-scale set (MatrixCity) \\
    MoGe-2/3~\cite{wang2025moge2,moge3} & crop with re-aimed camera (P); horizontal flip (C) & not stated & MoGe-2: 24 sets, 16 synthetic; includes a low-altitude drone set (MidAir) and a city-scale set (MatrixCity) \\
    DPT~\cite{ranftl2021dpt,ranftl2022midas} & crop; horizontal flip (P) & none (P: ``no other augmentations'') & web, stereo-movie and RGB-D sets; upright \\
    Depth Pro / Depth Pro 2~\cite{bochkovskii2025depthpro,depthpro2} & crops (P) & not stated & mostly synthetic plus real RGB-D \\
    Marigold v1 / V2~\cite{ke2024marigold,marigold2} & horizontal flip (v1 P; V2 C) & not stated & Hypersim and Virtual KITTI; upright \\
    UniDepth V2~\cite{piccinelli2025unidepthv2} & resize, crop, translation (P); horizontal flip (C) & not stated; no rotation in the code & many real and synthetic sets; includes a city-scale set (MatrixCity) \\
    VGGT-$\Omega$~\cite{vggtomega} & aspect-ratio crops (P) & $90^\circ$ turns in one self-supervised stage (P) & public sets plus Internet video; includes drone-flight synthetic sets (Mid-Air, TartanAirV2) \\
    \bottomrule
  \end{tabular}
\end{table*}

\section{Per-site counts}
\label{sec:s-sites}

\Cref{tab:s-site-mars,tab:s-site-moon} give $b/c$ for every site of the two confirmatory sets. Bold marks sites with
$b>c$. The pre-specified rule asks for $p<0.01$ over all tiles and $b>c$ in at least four of the six sites.

\begin{table*}[t]
  \caption{Mars-2, per site: t4 dunes, t5 south polar layered deposits, t6 volcano, t7 crater-wall gullies, t8 channels,
  t9 fresh crater. $p$: two-sided binomial test over all tiles. $^\dagger$Not part of the pre-specified tests.}
  \label{tab:s-site-mars}
  \centering\small
  \begin{tabular}{@{}lrrrrrrrr@{}}
\toprule
Model & t4 & t5 & t6 & t7 & t8 & t9 & sites $b>c$ & $p$ \\
\midrule
DA2-S & \textbf{39/0} & \textbf{36/1} & \textbf{27/1} & \textbf{25/0} & \textbf{34/0} & \textbf{15/2} & 6/6 & $6\cdot10^{-47}$ \\
DA2-B & \textbf{30/0} & \textbf{22/3} & \textbf{18/3} & \textbf{12/2} & \textbf{20/1} & \textbf{7/3} & 6/6 & $1\cdot10^{-20}$ \\
DA2-L & \textbf{27/0} & \textbf{6/2} & \textbf{15/2} & \textbf{7/6} & \textbf{21/0} & \textbf{4/1} & 6/6 & $4\cdot10^{-14}$ \\
DA3-S & \textbf{13/7} & \textbf{13/5} & \textbf{12/4} & \textbf{7/6} & \textbf{17/3} & \textbf{14/9} & 6/6 & $8\cdot10^{-5}$ \\
DA3-B & \textbf{14/7} & \textbf{9/5} & \textbf{10/6} & \textbf{17/5} & \textbf{21/3} & \textbf{15/6} & 6/6 & $7\cdot10^{-7}$ \\
DA3-L & \textbf{16/5} & \textbf{12/5} & \textbf{15/4} & \textbf{15/4} & \textbf{29/1} & \textbf{13/9} & 6/6 & $1\cdot10^{-10}$ \\
MoGe-2 & \textbf{10/2} & \textbf{8/2} & \textbf{4/3} & \textbf{15/0} & \textbf{22/0} & \textbf{6/5} & 6/6 & $6\cdot10^{-10}$ \\
MoGe-3 L & \textbf{9/6} & \textbf{5/3} & 4/6 & \textbf{8/2} & \textbf{20/1} & 3/14 & 4/6 & 0.075 \\
MoGe-3 g & \textbf{21/3} & \textbf{13/1} & \textbf{27/1} & \textbf{24/4} & \textbf{42/0} & \textbf{15/4} & 6/6 & $1\cdot10^{-28}$ \\
DPT-Hybrid & \textbf{19/3} & \textbf{31/0} & \textbf{20/6} & \textbf{22/2} & \textbf{27/3} & \textbf{20/1} & 6/6 & $2\cdot10^{-26}$ \\
DPT-Large & \textbf{22/4} & \textbf{36/1} & \textbf{26/2} & \textbf{19/2} & \textbf{22/4} & \textbf{23/6} & 6/6 & $6\cdot10^{-26}$ \\
Depth Pro & 4/15 & \textbf{19/6} & \textbf{10/9} & \textbf{7/5} & \textbf{12/3} & \textbf{8/7} & 5/6 & 0.172 \\
DP2-S & \textbf{11/5} & \textbf{9/5} & \textbf{10/4} & 7/9 & \textbf{12/2} & 8/14 & 4/6 & 0.082 \\
DP2-B & 5/13 & \textbf{16/5} & \textbf{11/9} & 4/8 & 6/7 & \textbf{11/9} & 3/6 & 0.922 \\
DP2-L & 2/5 & \textbf{12/0} & \textbf{10/0} & \textbf{13/3} & \textbf{21/1} & \textbf{15/1} & 5/6 & $6\cdot10^{-13}$ \\
DP2-H & \textbf{13/2} & 6/6 & \textbf{29/1} & \textbf{16/2} & \textbf{39/0} & \textbf{26/0} & 5/6 & $1\cdot10^{-26}$ \\
Marigold v1 (LCM) & \textbf{18/1} & \textbf{12/3} & \textbf{20/1} & \textbf{23/1} & \textbf{13/1} & \textbf{14/3} & 6/6 & $8\cdot10^{-20}$ \\
Marigold V2 & \textbf{12/10} & \textbf{34/3} & \textbf{27/1} & \textbf{19/1} & \textbf{43/1} & \textbf{22/2} & 6/6 & $7\cdot10^{-29}$ \\
UniDepth V2 S & \textbf{12/2} & \textbf{26/2} & \textbf{17/2} & \textbf{8/1} & \textbf{6/4} & 5/6 & 5/6 & $1\cdot10^{-9}$ \\
UniDepth V2 B & \textbf{11/2} & \textbf{34/0} & \textbf{18/2} & \textbf{16/3} & \textbf{10/1} & \textbf{13/2} & 6/6 & $2\cdot10^{-20}$ \\
UniDepth V2 L & \textbf{8/1} & \textbf{24/0} & \textbf{16/1} & \textbf{7/5} & \textbf{21/0} & \textbf{7/6} & 6/6 & $1\cdot10^{-13}$ \\
\midrule
VGGT-$\Omega$ 1B$^\dagger$ & \textbf{7/2} & \textbf{21/3} & \textbf{25/0} & \textbf{28/0} & \textbf{26/0} & \textbf{18/4} & 6/6 & $3\cdot10^{-27}$ \\
\bottomrule
\end{tabular}
\end{table*}

\begin{table*}[t]
  \caption{Moon, per site: m1 rim of Mare Crisium (keyword ``mare''), m2 highland, m3 rille, m4 dome, m5 scarp, m6 fresh crater. m4 has 23 tiles, the
  others 50.}
  \label{tab:s-site-moon}
  \centering\small
  \begin{tabular}{@{}lrrrrrrrr@{}}
\toprule
Model & m1 & m2 & m3 & m4 & m5 & m6 & sites $b>c$ & $p$ \\
\midrule
DA2-S & \textbf{24/0} & \textbf{29/0} & \textbf{17/5} & \textbf{13/0} & \textbf{20/0} & \textbf{25/3} & 6/6 & $6\cdot10^{-29}$ \\
DA2-B & \textbf{23/3} & \textbf{21/1} & \textbf{19/1} & \textbf{13/0} & \textbf{25/0} & \textbf{14/4} & 6/6 & $1\cdot10^{-24}$ \\
DA2-L & \textbf{13/1} & \textbf{18/1} & \textbf{16/0} & \textbf{12/0} & \textbf{17/0} & \textbf{17/3} & 6/6 & $5\cdot10^{-22}$ \\
DA3-S & \textbf{9/2} & \textbf{15/4} & \textbf{10/3} & \textbf{5/2} & \textbf{15/5} & \textbf{11/5} & 6/6 & $2\cdot10^{-6}$ \\
DA3-B & \textbf{12/4} & \textbf{16/3} & \textbf{9/3} & \textbf{4/0} & \textbf{18/4} & \textbf{8/5} & 6/6 & $2\cdot10^{-7}$ \\
DA3-L & \textbf{12/6} & \textbf{14/8} & \textbf{16/2} & \textbf{7/1} & \textbf{19/4} & 9/9 & 5/6 & $6\cdot10^{-6}$ \\
MoGe-2 & \textbf{6/2} & \textbf{7/1} & \textbf{5/4} & \textbf{6/0} & 2/3 & \textbf{11/3} & 5/6 & $9\cdot10^{-4}$ \\
MoGe-3 L & \textbf{4/3} & \textbf{10/1} & 2/3 & \textbf{9/0} & \textbf{6/2} & \textbf{9/6} & 5/6 & 0.001 \\
MoGe-3 g & \textbf{22/2} & \textbf{25/0} & \textbf{15/1} & \textbf{12/0} & \textbf{24/1} & \textbf{18/5} & 6/6 & $8\cdot10^{-25}$ \\
DPT-Hybrid & 12/13 & \textbf{22/5} & \textbf{19/5} & \textbf{8/2} & \textbf{15/5} & \textbf{12/7} & 5/6 & $6\cdot10^{-6}$ \\
DPT-Large & \textbf{16/4} & \textbf{21/1} & \textbf{16/4} & \textbf{5/4} & \textbf{15/2} & \textbf{18/4} & 6/6 & $2\cdot10^{-12}$ \\
Depth Pro & 6/16 & 5/10 & 3/8 & 3/5 & 7/7 & 8/10 & 0/6 & 0.014 \\
DP2-S & \textbf{12/8} & \textbf{9/4} & 4/10 & \textbf{5/1} & 5/9 & 6/9 & 3/6 & 1.000 \\
DP2-B & \textbf{7/5} & 6/7 & 5/9 & 2/5 & \textbf{15/7} & 5/12 & 2/6 & 0.665 \\
DP2-L & \textbf{5/1} & \textbf{9/1} & \textbf{10/3} & \textbf{4/1} & \textbf{5/1} & 6/6 & 5/6 & $4\cdot10^{-4}$ \\
DP2-H & \textbf{20/3} & \textbf{21/1} & \textbf{31/0} & \textbf{10/0} & \textbf{29/0} & \textbf{18/2} & 6/6 & $4\cdot10^{-31}$ \\
Marigold v1 (LCM) & \textbf{8/6} & 7/8 & \textbf{8/4} & \textbf{1/0} & \textbf{6/5} & \textbf{12/3} & 5/6 & 0.068 \\
Marigold V2 & \textbf{8/3} & \textbf{13/9} & \textbf{11/9} & 2/4 & \textbf{7/5} & \textbf{10/6} & 5/6 & 0.133 \\
UniDepth V2 S & 3/3 & \textbf{5/3} & \textbf{13/4} & \textbf{3/2} & 6/9 & \textbf{6/4} & 4/6 & 0.200 \\
UniDepth V2 B & \textbf{3/0} & \textbf{9/3} & \textbf{7/6} & \textbf{3/0} & \textbf{6/3} & \textbf{6/3} & 6/6 & 0.009 \\
UniDepth V2 L & \textbf{9/3} & \textbf{11/1} & 3/4 & \textbf{5/1} & 5/5 & \textbf{13/5} & 4/6 & 0.001 \\
\midrule
VGGT-$\Omega$ 1B$^\dagger$ & \textbf{11/1} & \textbf{10/0} & \textbf{19/2} & \textbf{4/0} & \textbf{17/0} & \textbf{10/7} & 6/6 & $2\cdot10^{-12}$ \\
\bottomrule
\end{tabular}
\end{table*}

\section{Site-level inference and continuous measures}
\label{sec:s-boot}

Tiles from one site share the Sun, the sensor and the terrain type, so they are not independent. \Cref{tab:s-boot}
gives two site-aware analyses, both exploratory. The first is a two-stage cluster bootstrap on each confirmatory set
alone: sites, then tiles within each resampled site, with 5000 replicates and a fixed seed. The second is an exact
one-sided sign-flip test of the mean per-site net flip rate, over all $2^n$ sign patterns. With six sites the smallest
possible $p$ is 0.016; with the 12 confirmatory sites together it is $2.4\cdot10^{-4}$.

\Cref{tab:s-confident} addresses the dichotomy at $r=0$. It gives the paired flips among tiles on which the model's
relief is clearly signed in both orientations ($|r|>0.2$), and a Wilcoxon signed-rank test on $r_\text{top}-r_\text{bottom}$
over all tiles.

On the six Mars-2 sites alone the sign-flip test gives $p\le\PermMarsMax$ for every model confirmed there, and over the
12 Mars-2 and Moon sites $p<0.01$ for all \NPermSig (largest $p=\PermMaxConf$). The Wilcoxon test gives
$p\le\WilMaxConfMars$ for every confirmed model on Mars-2. In the bootstrap on Mars-2, the 95\% interval of $b/(b+c)$ lies
above 0.5 for all \NCIMarsAbove (lowest bound \MinCIMars).

\begin{table*}[t]
  \caption{Cluster bootstrap of $b/(b+c)$ on each confirmatory set alone, and the exact site-level sign-flip test
  (one-sided).}
  \label{tab:s-boot}
  \centering\small\setlength{\tabcolsep}{4pt}
  \begin{tabular}{@{}lrrrrr@{}}
\toprule
& \multicolumn{2}{c}{$b/(b{+}c)$ [95\% CI]} & \multicolumn{3}{c}{site-level sign-flip $p$} \\ \cmidrule(lr){2-3}\cmidrule(l){4-6} Model & Mars-2 & Moon & Mars-2 & Moon & 12 sites \\
\midrule
DA2-S & 0.98 [0.93, 1.00] & 0.94 [0.85, 1.00] & 0.016 & 0.016 & 0.0002 \\
DA2-B & 0.90 [0.80, 0.97] & 0.93 [0.84, 0.99] & 0.016 & 0.016 & 0.0002 \\
DA2-L & 0.88 [0.67, 0.98] & 0.95 [0.88, 1.00] & 0.016 & 0.016 & 0.0002 \\
DA3-S & 0.69 [0.57, 0.81] & 0.76 [0.65, 0.85] & 0.016 & 0.016 & 0.0002 \\
DA3-B & 0.73 [0.61, 0.83] & 0.78 [0.66, 0.88] & 0.016 & 0.016 & 0.0002 \\
DA3-L & 0.78 [0.64, 0.89] & 0.72 [0.57, 0.85] & 0.016 & 0.031 & 0.0005 \\
MoGe-2 & 0.84 [0.63, 0.97] & 0.74 [0.55, 0.90] & 0.016 & 0.047 & 0.0012 \\
MoGe-3 L & 0.60 [0.32, 0.85] & 0.73 [0.53, 0.91] & 0.297 & 0.047 & 0.0581 \\
MoGe-3 g & 0.92 [0.83, 0.98] & 0.93 [0.85, 0.99] & 0.016 & 0.016 & 0.0002 \\
DPT-Hybrid & 0.90 [0.82, 0.97] & 0.70 [0.57, 0.82] & 0.016 & 0.031 & 0.0005 \\
DPT-Large & 0.89 [0.81, 0.95] & 0.83 [0.72, 0.92] & 0.016 & 0.016 & 0.0002 \\
Depth Pro & 0.57 [0.37, 0.75] & 0.36 [0.25, 0.50] & 0.219 & 1.000 & 0.6880 \\
DP2-S & 0.59 [0.43, 0.77] & 0.50 [0.33, 0.67] & 0.156 & 0.406 & 0.1453 \\
DP2-B & 0.51 [0.34, 0.66] & 0.47 [0.30, 0.63] & 0.469 & 0.734 & 0.6333 \\
DP2-L & 0.88 [0.70, 0.99] & 0.75 [0.57, 0.91] & 0.031 & 0.031 & 0.0010 \\
DP2-H & 0.92 [0.77, 0.99] & 0.96 [0.89, 1.00] & 0.031 & 0.016 & 0.0005 \\
Marigold v1 (LCM) & 0.91 [0.82, 0.97] & 0.62 [0.46, 0.77] & 0.016 & 0.047 & 0.0007 \\
Marigold V2 & 0.90 [0.76, 0.97] & 0.59 [0.46, 0.70] & 0.016 & 0.109 & 0.0024 \\
UniDepth V2 S & 0.81 [0.61, 0.93] & 0.59 [0.41, 0.76] & 0.031 & 0.156 & 0.0073 \\
UniDepth V2 B & 0.91 [0.82, 0.97] & 0.69 [0.53, 0.87] & 0.016 & 0.016 & 0.0002 \\
UniDepth V2 L & 0.86 [0.66, 0.98] & 0.71 [0.53, 0.86] & 0.016 & 0.062 & 0.0015 \\
\midrule
VGGT-$\Omega$ 1B$^\dagger$ & 0.93 [0.84, 0.99] & 0.88 [0.71, 1.00] & 0.016 & 0.016 & 0.0002 \\
\bottomrule
\end{tabular}
\end{table*}

\begin{table*}[t]
  \caption{Paired flips among clearly signed tiles ($|r|>0.2$ with the light at the top and at the bottom; $n$ such
  tiles), and the median of $r_\text{top}-r_\text{bottom}$ over all tiles with a two-sided Wilcoxon signed-rank test.}
  \label{tab:s-confident}
  \centering\small
  \begin{tabular}{@{}lrrrr@{}}
\toprule
& \multicolumn{2}{c}{confident tiles $b/c$ ($n$)} & \multicolumn{2}{c}{median $r_\mathrm{top}-r_\mathrm{bot}$ (Wilcoxon $p$)} \\ \cmidrule(lr){2-3}\cmidrule(l){4-5} Model & Mars-2 & Moon & Mars-2 & Moon \\
\midrule
DA2-S & 54/0 (80) & 32/0 (51) & +0.155 ($6\cdot10^{-42}$) & +0.158 ($2\cdot10^{-33}$) \\
DA2-B & 35/3 (91) & 36/0 (89) & +0.083 ($1\cdot10^{-30}$) & +0.169 ($4\cdot10^{-36}$) \\
DA2-L & 33/1 (110) & 31/0 (98) & +0.029 ($2\cdot10^{-18}$) & +0.114 ($9\cdot10^{-31}$) \\
DA3-S & 13/2 (46) & 10/1 (42) & +0.034 ($5\cdot10^{-11}$) & +0.049 ($1\cdot10^{-11}$) \\
DA3-B & 13/4 (42) & 7/4 (40) & +0.031 ($4\cdot10^{-10}$) & +0.051 ($3\cdot10^{-11}$) \\
DA3-L & 16/2 (51) & 13/0 (36) & +0.046 ($3\cdot10^{-16}$) & +0.065 ($1\cdot10^{-11}$) \\
MoGe-2 & 18/2 (78) & 5/1 (84) & +0.029 ($6\cdot10^{-16}$) & +0.026 ($3\cdot10^{-8}$) \\
MoGe-3 L & 16/5 (85) & 5/2 (86) & +0.013 ($4\cdot10^{-4}$) & +0.021 ($1\cdot10^{-6}$) \\
MoGe-3 g & 57/1 (84) & 19/0 (65) & +0.116 ($5\cdot10^{-32}$) & +0.150 ($2\cdot10^{-32}$) \\
DPT-Hybrid & 26/1 (52) & 15/0 (39) & +0.097 ($2\cdot10^{-31}$) & +0.067 ($1\cdot10^{-9}$) \\
DPT-Large & 31/1 (57) & 12/0 (43) & +0.123 ($5\cdot10^{-31}$) & +0.100 ($9\cdot10^{-19}$) \\
Depth Pro & 5/6 (66) & 0/6 (55) & +0.017 (0.004) & $-$0.015 (0.016) \\
DP2-S & 4/5 (40) & 3/3 (49) & +0.004 (0.336) & +0.004 (0.183) \\
DP2-B & 4/8 (47) & 3/3 (44) & +0.009 (0.483) & $-$0.013 (0.176) \\
DP2-L & 16/1 (62) & 4/0 (61) & +0.053 ($1\cdot10^{-22}$) & +0.020 ($1\cdot10^{-9}$) \\
DP2-H & 49/0 (76) & 37/0 (61) & +0.090 ($1\cdot10^{-35}$) & +0.163 ($3\cdot10^{-37}$) \\
Marigold v1 (LCM) & 12/2 (43) & 1/0 (41) & +0.058 ($2\cdot10^{-24}$) & +0.011 (0.073) \\
Marigold V2 & 52/2 (79) & 5/3 (58) & +0.113 ($2\cdot10^{-30}$) & +0.021 (0.002) \\
UniDepth V2 S & 10/1 (47) & 1/2 (50) & +0.046 ($8\cdot10^{-19}$) & +0.017 ($6\cdot10^{-4}$) \\
UniDepth V2 B & 10/0 (44) & 1/0 (62) & +0.069 ($3\cdot10^{-27}$) & +0.019 ($1\cdot10^{-8}$) \\
UniDepth V2 L & 19/4 (77) & 3/2 (77) & +0.044 ($4\cdot10^{-16}$) & +0.034 ($3\cdot10^{-8}$) \\
\midrule
VGGT-$\Omega$ 1B$^\dagger$ & 34/1 (69) & 8/0 (63) & +0.105 ($2\cdot10^{-37}$) & +0.089 ($1\cdot10^{-31}$) \\
\bottomrule
\end{tabular}
\end{table*}

\section{Light-direction tuning}
\label{sec:s-tuning}

\begin{figure*}[t]
  \centering
  \includegraphics[width=0.86\linewidth]{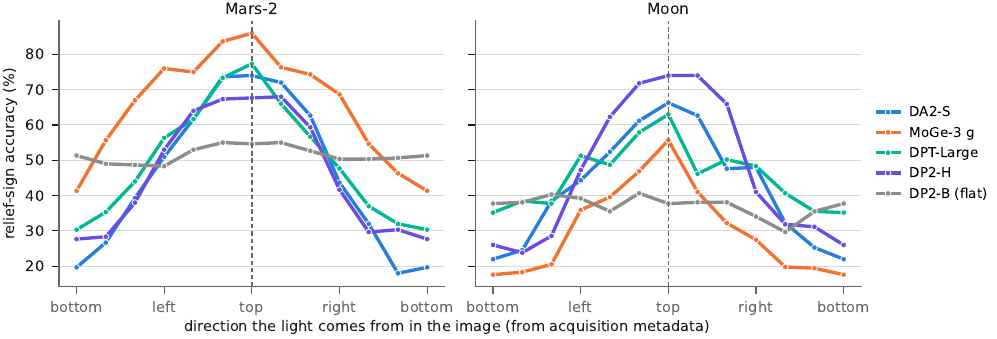}
  \caption{Relief-sign accuracy as a function of where the light comes from in the image, over all Mars-2 and Moon tiles
  and all 12 rotations, for five models chosen to illustrate the range: four with the prior, from four families, and DP2-B, which shows none here (it does on renders, \cref{sec:s-relight}). The light direction is taken from the acquisition metadata, not from the DTM. Models with the prior peak
  when the light comes from the top; DP2-B is flat. Earth has one Sun direction per block and is not shown.}
  \label{fig:s-tuning}
\end{figure*}

For each model and set we fit $\text{acc}(\theta)=a_0+a_1\cos\theta+a_2\sin\theta$ by least squares to the binary
relief sign of every tile in all 12 rotations. Here $\theta$ is the light azimuth in the image (0 = top). The preferred
direction is $\operatorname{atan2}(a_2,a_1)$, and the modulation is $\sqrt{a_1^2+a_2^2}$ in accuracy points
(\cref{tab:s-tuning}); \cref{fig:s-tuning} shows the accuracy curves for five models. The light azimuth comes either from the per-tile DTM fit or from the metadata. The metadata gives
one Sun direction per site (\cref{tab:s-sun}). For Mars it comes from the sub-solar and north azimuths in the HiRISE RDR
label, mapped to the DTM grid through its map projection. For the Moon it is computed with the NAIF DE421 ephemeris and
lunar orientation kernels at the image time.

The Sun direction differs between sites (on the Moon from {\SunMinMoon}$^\circ$ to {\SunMaxMoon}$^\circ$), and so does
the rotation that puts it at the top. Per site, the preferred direction lies within $30^\circ$ of the top in \NSiteWithin
of the \NSiteCells model--site pairs (median deviation {\SiteDevMedian}$^\circ$).

\begin{table*}[t]
  \caption{Preferred light direction (degrees clockwise from the image top, so $350^\circ$ is $10^\circ$ to the left)
  and modulation in accuracy points (in brackets). ``meta'': light direction from the metadata.}
  \label{tab:s-tuning}
  \centering\small
  \begin{tabular}{@{}lrrrrr@{}}
\toprule
Model & Mars-2 & Mars-2 (meta) & Moon & Moon (meta) & Mars-1 \\
\midrule
DA2-S & 3$^{\circ}$ (29.4) & 4$^{\circ}$ (28.4) & 4$^{\circ}$ (21.1) & 2$^{\circ}$ (20.3) & 2$^{\circ}$ (24.0) \\
DA2-B & 10$^{\circ}$ (17.0) & 14$^{\circ}$ (16.9) & 12$^{\circ}$ (19.3) & 12$^{\circ}$ (19.1) & 16$^{\circ}$ (21.0) \\
DA2-L & 4$^{\circ}$ (11.4) & 12$^{\circ}$ (12.3) & 5$^{\circ}$ (14.0) & 4$^{\circ}$ (14.3) & 31$^{\circ}$ (12.5) \\
DA3-S & 351$^{\circ}$ (10.5) & 355$^{\circ}$ (9.2) & 7$^{\circ}$ (11.7) & 4$^{\circ}$ (10.7) & 9$^{\circ}$ (6.4) \\
DA3-B & 351$^{\circ}$ (9.6) & 358$^{\circ}$ (9.5) & 342$^{\circ}$ (10.6) & 343$^{\circ}$ (10.8) & 2$^{\circ}$ (12.6) \\
DA3-L & 335$^{\circ}$ (14.6) & 337$^{\circ}$ (13.6) & 331$^{\circ}$ (10.4) & 332$^{\circ}$ (10.5) & 345$^{\circ}$ (14.6) \\
MoGe-2 & 11$^{\circ}$ (9.9) & 10$^{\circ}$ (9.2) & 1$^{\circ}$ (6.5) & 8$^{\circ}$ (6.0) & 32$^{\circ}$ (11.8) \\
MoGe-3 L & 334$^{\circ}$ (4.4) & 334$^{\circ}$ (3.8) & 319$^{\circ}$ (7.7) & 320$^{\circ}$ (7.2) & 44$^{\circ}$ (4.0) \\
MoGe-3 g & 356$^{\circ}$ (19.4) & 357$^{\circ}$ (18.6) & 355$^{\circ}$ (17.6) & 353$^{\circ}$ (16.4) & 347$^{\circ}$ (17.8) \\
DPT-Hybrid & 359$^{\circ}$ (22.5) & 357$^{\circ}$ (21.8) & 359$^{\circ}$ (9.0) & 4$^{\circ}$ (8.0) & 357$^{\circ}$ (22.9) \\
DPT-Large & 0$^{\circ}$ (22.6) & 359$^{\circ}$ (21.8) & 358$^{\circ}$ (11.1) & 359$^{\circ}$ (10.5) & 0$^{\circ}$ (22.4) \\
Depth Pro & 296$^{\circ}$ (4.8) & 291$^{\circ}$ (5.8) & 216$^{\circ}$ (7.9) & 228$^{\circ}$ (6.8) & 308$^{\circ}$ (7.9) \\
DP2-S & 8$^{\circ}$ (3.9) & 18$^{\circ}$ (3.5) & 22$^{\circ}$ (3.2) & 19$^{\circ}$ (3.1) & 30$^{\circ}$ (4.1) \\
DP2-B & 15$^{\circ}$ (3.8) & 24$^{\circ}$ (2.7) & 287$^{\circ}$ (2.7) & 297$^{\circ}$ (2.6) & 287$^{\circ}$ (1.1) \\
DP2-L & 2$^{\circ}$ (15.4) & 2$^{\circ}$ (14.9) & 9$^{\circ}$ (6.3) & 2$^{\circ}$ (6.1) & 342$^{\circ}$ (15.1) \\
DP2-H & 1$^{\circ}$ (22.9) & 2$^{\circ}$ (22.7) & 8$^{\circ}$ (26.0) & 6$^{\circ}$ (26.9) & 7$^{\circ}$ (26.7) \\
Marigold v1 (LCM) & 12$^{\circ}$ (16.3) & 11$^{\circ}$ (15.9) & 22$^{\circ}$ (5.3) & 33$^{\circ}$ (5.0) & 25$^{\circ}$ (15.2) \\
Marigold V2 & 9$^{\circ}$ (28.0) & 6$^{\circ}$ (27.3) & 64$^{\circ}$ (10.2) & 55$^{\circ}$ (8.8) & 4$^{\circ}$ (27.4) \\
UniDepth V2 S & 355$^{\circ}$ (9.1) & 350$^{\circ}$ (8.8) & 332$^{\circ}$ (2.3) & 325$^{\circ}$ (2.4) & 344$^{\circ}$ (9.0) \\
UniDepth V2 B & 6$^{\circ}$ (15.4) & 1$^{\circ}$ (14.4) & 9$^{\circ}$ (4.0) & 11$^{\circ}$ (3.2) & 355$^{\circ}$ (12.7) \\
UniDepth V2 L & 3$^{\circ}$ (11.5) & 1$^{\circ}$ (11.4) & 11$^{\circ}$ (2.7) & 357$^{\circ}$ (2.3) & 45$^{\circ}$ (7.2) \\
\midrule
VGGT-$\Omega$ 1B$^\dagger$ & 0$^{\circ}$ (18.9) & 358$^{\circ}$ (17.5) & 18$^{\circ}$ (12.3) & 16$^{\circ}$ (11.9) & 6$^{\circ}$ (19.7) \\
\bottomrule
\end{tabular}
\end{table*}

\begin{table}[t]
  \caption{Sun azimuth in the native image frame (clockwise from the top): metadata against the circular mean of the
  per-tile DTM fit at rotation $0^\circ$.}
  \label{tab:s-sun}
  \centering\small
  \begin{tabular}{@{}lrrr@{}}
\toprule
Site & metadata & DTM fit & difference \\
\midrule
t1 & 256$^{\circ}$ & 274$^{\circ}$ & 19$^{\circ}$ \\
t2 & 279$^{\circ}$ & 288$^{\circ}$ & 8$^{\circ}$ \\
t3 & 293$^{\circ}$ & 290$^{\circ}$ & 3$^{\circ}$ \\
t4 & 69$^{\circ}$ & 49$^{\circ}$ & 20$^{\circ}$ \\
t5 & 68$^{\circ}$ & 81$^{\circ}$ & 13$^{\circ}$ \\
t6 & 279$^{\circ}$ & 284$^{\circ}$ & 6$^{\circ}$ \\
t7 & 284$^{\circ}$ & 293$^{\circ}$ & 9$^{\circ}$ \\
t8 & 285$^{\circ}$ & 279$^{\circ}$ & 5$^{\circ}$ \\
t9 & 278$^{\circ}$ & 282$^{\circ}$ & 4$^{\circ}$ \\
m1 & 243$^{\circ}$ & 249$^{\circ}$ & 6$^{\circ}$ \\
m2 & 90$^{\circ}$ & 86$^{\circ}$ & 4$^{\circ}$ \\
m3 & 303$^{\circ}$ & 297$^{\circ}$ & 6$^{\circ}$ \\
m4 & 144$^{\circ}$ & 153$^{\circ}$ & 9$^{\circ}$ \\
m5 & 41$^{\circ}$ & 43$^{\circ}$ & 3$^{\circ}$ \\
m6 & 70$^{\circ}$ & 66$^{\circ}$ & 4$^{\circ}$ \\
\bottomrule
\end{tabular}
\end{table}

\section{Synthetic results with the texture control}
\label{sec:s-synthetic}

\paragraph{Stimuli.}
The 500 height fields have $512\times512$ pixels, 100 of each of five types: Gaussian bump, Gaussian dimple,
crater (bowl with raised rim), dome with moat, and a random mixture of bumps and dimples. Size and position are random,
with a fixed seed. Each field is shaded with a Lambertian model (albedo 0.8, ambient 0.1, light elevation $45^\circ$,
orthographic top view) under 12 light azimuths spaced $30^\circ$ apart. As a control, the same height fields are
paired with a shading-free random texture rotated through the same 12 angles.

\paragraph{Results.}
\Cref{tab:s-synthetic} gives the full synthetic results. The texture control carries no relief information, so its
flips are noise. Several models, for example DA3-S/B/L, DP2-S, MoGe-3 g and VGGT-$\Omega$, flip often on the texture
images, about equally in both directions. Their predicted relief follows the texture and changes when the texture
rotates. Only an imbalance $b\neq c$ on the shaded images indicates a light prior. \Cref{tab:s-types} shows why the synthetic
net flip rate is a poor probe for some models. They answer by shape type more than by shading: DPT-Large calls every
bump and every dimple raised, and several models get every dimple right and almost no bump.

\begin{figure}[t]
  \centering
  \includegraphics[width=\linewidth]{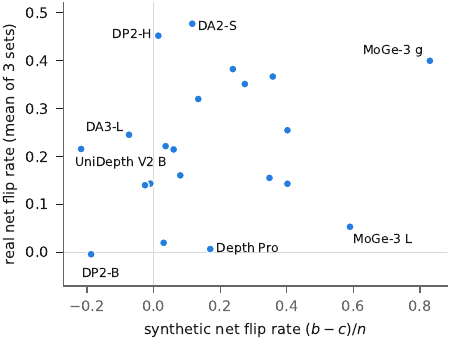}
  \caption{Exploratory. Net flip rate $(b-c)/n$ on the synthetic height fields against the mean over the three
  planetary sets, one dot per model. Spearman $\rho=\RhoSynReal$, 95\% CI \CISynReal.}
  \label{fig:s-synreal}
\end{figure}

\Cref{fig:s-synreal} compares the synthetic and the real effect across models (exploratory). The two Mars sets agree
closely (\RhoMoMn), but Mars-2 and the Moon only moderately (\RhoMnMm, \CIMnMm), so real sets are not interchangeable
either. MoGe-3 L has the second-strongest synthetic effect (\bc{moge3l}{sy}) but no confirmed prior on Mars-2
(\bc{moge3l}{mn}). Our probe also differs from the real test: it rotates the light rather than the image and uses a
single light elevation.

\begin{table*}[t]
  \caption{Synthetic height fields (exploratory): relief-sign accuracy with the light from the top and from the bottom,
  paired flips on the shaded images, binomial $p$, and paired flips on the shading-free texture control.}
  \label{tab:s-synthetic}
  \centering\small
  \begin{tabular}{@{}lrrrrr@{}}
\toprule
Model & top (\%) & bottom (\%) & $b/c$ shaded & $p$ & $b/c$ texture \\
\midrule
DA2-S & 58 & 46 & 59/1 & $1\cdot10^{-16}$ & 3/2 \\
DA2-B & 69 & 33 & 179/0 & $3\cdot10^{-54}$ & 1/1 \\
DA2-L & 72 & 31 & 202/1 & $3\cdot10^{-59}$ & 2/1 \\
DA3-S & 65 & 30 & 177/3 & $1\cdot10^{-48}$ & 62/61 \\
DA3-B & 53 & 47 & 156/126 & 0.084 & 100/92 \\
DA3-L & 48 & 56 & 81/118 & 0.011 & 99/95 \\
MoGe-2 & 71 & 31 & 203/2 & $8\cdot10^{-58}$ & 49/76 \\
MoGe-3 L & 81 & 22 & 296/1 & $2\cdot10^{-87}$ & 50/75 \\
MoGe-3 g & 92 & 9 & 420/5 & $3\cdot10^{-117}$ & 94/94 \\
DPT-Hybrid & 65 & 37 & 141/4 & $8\cdot10^{-37}$ & 13/18 \\
DPT-Large & 60 & 36 & 137/18 & $8\cdot10^{-24}$ & 22/30 \\
Depth Pro & 57 & 40 & 18/1 & $8\cdot10^{-5}$ & 19/25 \\
DP2-S & 49 & 46 & 17/2 & $7\cdot10^{-4}$ & 90/88 \\
DP2-B & 40 & 59 & 19/113 & $2\cdot10^{-17}$ & 17/19 \\
DP2-L & 56 & 48 & 61/21 & $1\cdot10^{-5}$ & 47/63 \\
DP2-H & 48 & 47 & 24/17 & 0.349 & 73/54 \\
Marigold v1 (LCM) & 53 & 49 & 36/18 & 0.020 & 36/16 \\
Marigold V2 & 55 & 42 & 97/30 & $2\cdot10^{-9}$ & 30/35 \\
UniDepth V2 S & 51 & 52 & 51/56 & 0.699 & 5/4 \\
UniDepth V2 B & 42 & 64 & 10/119 & $8\cdot10^{-25}$ & 7/4 \\
UniDepth V2 L & 54 & 56 & 4/17 & 0.007 & 0/1 \\
\midrule
VGGT-$\Omega$ 1B$^\dagger$ & 63 & 36 & 139/3 & $2\cdot10^{-37}$ & 98/97 \\
\bottomrule
\end{tabular}
\end{table*}

\begin{table}[t]
  \caption{Synthetic relief-sign accuracy (\%) per stimulus type with the light from the top.}
  \label{tab:s-types}
  \centering\small\setlength{\tabcolsep}{3pt}
  \begin{tabular}{@{}lrrrrr@{}}
\toprule
Model & bump & dimple & crater & dome+moat & mixed \\
\midrule
DA2-S & 0 & 100 & 100 & 28 & 62 \\
DA2-B & 0 & 100 & 100 & 68 & 76 \\
DA2-L & 0 & 100 & 84 & 100 & 74 \\
DA3-S & 98 & 34 & 100 & 40 & 53 \\
DA3-B & 41 & 6 & 100 & 61 & 56 \\
DA3-L & 50 & 26 & 86 & 27 & 53 \\
MoGe-2 & 8 & 100 & 90 & 100 & 56 \\
MoGe-3 L & 26 & 99 & 100 & 100 & 79 \\
MoGe-3 g & 93 & 100 & 100 & 100 & 68 \\
DPT-Hybrid & 71 & 78 & 100 & 0 & 74 \\
DPT-Large & 100 & 0 & 85 & 84 & 32 \\
Depth Pro & 100 & 0 & 40 & 100 & 45 \\
DP2-S & 98 & 0 & 0 & 100 & 49 \\
DP2-B & 1 & 100 & 0 & 47 & 52 \\
DP2-L & 0 & 100 & 37 & 78 & 67 \\
DP2-H & 92 & 2 & 0 & 100 & 48 \\
Marigold v1 (LCM) & 5 & 92 & 91 & 28 & 47 \\
Marigold V2 & 5 & 90 & 100 & 36 & 45 \\
UniDepth V2 S & 7 & 71 & 100 & 21 & 55 \\
UniDepth V2 B & 0 & 100 & 13 & 34 & 63 \\
UniDepth V2 L & 0 & 100 & 80 & 29 & 60 \\
\midrule
VGGT-$\Omega$ 1B$^\dagger$ & 92 & 75 & 0 & 100 & 47 \\
\bottomrule
\end{tabular}
\end{table}

\section{Earth: protocol details and full results}
\label{sec:s-earth}

\paragraph{Protocol.}
The Earth test was written down, with its decision rule and secondary analyses, before any tile was cut or any image
was looked at; the dated log is released with the code. Candidates were the $10\times10$\,km blocks of the national
1\,km grid that both SWISSIMAGE (2\,m) and swissSURFACE3D cover completely, visited in an order shuffled with a fixed
seed. A block was accepted if the plane-detrended height of its central 1\,km tile had a standard deviation of at least
20\,m; only the height model was read. The first six accepted blocks are confirmatory; the seventh served only to check
the pipeline. For each 1\,km tile we use the most recent year of each product, so image and surface model can differ by
up to \EYearGapMax years (median \EYearGapMedian). Windows ($363\times363$ pixels, 726\,m) and the central crop
($256\times256$, 512\,m) are cut as for Mars-2. The native RGB image is the primary input. The secondary input is the
grey, 1--99 percentile stretched input of the planetary sets, so the two inputs differ in colour and contrast together.
The light is fitted per rotated tile from the surface normals; a secondary analysis uses one direction per block (the
circular mean of the rotation-$0^\circ$ fits), which removes per-tile fitting noise.

\paragraph{Interim look and checks.}
One logged interim look at the 16 models that finished first, taken with every rule already fixed, revealed the Depth
Pro sign error (\cref{sec:s-prereg}); all results use the corrected sign. Correlations were undefined in \ENaNRows of the rows of \ENaNModels (300 tiles and 12 rotations each). As pre-specified, these count as wrong signs. Dropping the affected tiles, the
pre-specified check, changes only \ENaNChanged, which would then be confirmed (\ENaNbc, $p=\ENaNp$).

\begin{table*}[t]
  \caption{Earth (\ENTiles tiles from \ENBlocks Swiss blocks). Blocks: number of the six blocks with $b>c$. Top and
  native: relief-sign accuracy (\%) with the fitted light at the top and in the north-up orientation. $^\circ$Not
  confirmed on Mars-2, so outside the decision rule. $^\dagger$Reported separately.}
  \label{tab:s-earth}
  \centering\small
  \begin{tabular}{@{}lrrcrrcrc@{}}
\toprule
 & \multicolumn{6}{c}{native RGB (primary)} & \multicolumn{2}{c}{grey (secondary)} \\
\cmidrule(lr){2-7}\cmidrule(l){8-9}
Model & $b/c$ & $p$ & blocks & top & native & conf. & $b/c$ & conf. \\
\midrule
DA2-S & 86/8 & $1.2\!\cdot\!10^{-17}$ & 6/6 & 93 & 70 & \cmark & 89/11 & \cmark \\
DA2-B & 21/5 & $2.5\!\cdot\!10^{-3}$ & 4/6 & 97 & 93 & \cmark & 23/7 & \cmark \\
DA2-L & 16/2 & $1.3\!\cdot\!10^{-3}$ & 3/6 & 98 & 94 & \xmark & 17/8 & \xmark \\
DA3-S & 119/24 & $2.5\!\cdot\!10^{-16}$ & 6/6 & 73 & 44 & \cmark & 92/28 & \cmark \\
DA3-B & 116/32 & $2.2\!\cdot\!10^{-12}$ & 6/6 & 71 & 49 & \cmark & 101/30 & \cmark \\
DA3-L & 89/23 & $2.4\!\cdot\!10^{-10}$ & 6/6 & 71 & 50 & \cmark & 83/39 & \cmark \\
MoGe-2 & 16/5 & 0.027 & 6/6 & 98 & 95 & \xmark & 23/9 & \xmark \\
MoGe-3 L$^\circ$ & 12/3 & 0.035 & 4/6 & 98 & 96 & \xmark & 15/6 & \xmark \\
MoGe-3 g & 9/4 & 0.267 & 4/6 & 98 & 97 & \xmark & 22/4 & \cmark \\
DPT-Hybrid & 86/34 & $2.3\!\cdot\!10^{-6}$ & 6/6 & 72 & 53 & \cmark & 100/21 & \cmark \\
DPT-Large & 96/28 & $6.5\!\cdot\!10^{-10}$ & 6/6 & 77 & 60 & \cmark & 107/32 & \cmark \\
Depth Pro$^\circ$ & 31/13 & $9.6\!\cdot\!10^{-3}$ & 5/6 & 91 & 82 & \cmark & 68/17 & \cmark \\
DP2-S$^\circ$ & 104/35 & $3.9\!\cdot\!10^{-9}$ & 6/6 & 62 & 37 & \cmark & 80/51 & \xmark \\
DP2-B$^\circ$ & 57/32 & 0.011 & 5/6 & 69 & 59 & \xmark & 55/33 & \xmark \\
DP2-L & 121/13 & $4.1\!\cdot\!10^{-23}$ & 6/6 & 89 & 57 & \cmark & 105/14 & \cmark \\
DP2-H & 54/9 & $6.1\!\cdot\!10^{-9}$ & 6/6 & 93 & 77 & \cmark & 61/13 & \cmark \\
Marigold v1 (LCM) & 33/40 & 0.483 & 2/6 & 53 & 60 & \xmark & 36/27 & \xmark \\
Marigold V2 & 92/37 & $1.4\!\cdot\!10^{-6}$ & 5/6 & 70 & 49 & \cmark & 118/33 & \cmark \\
UniDepth V2 S & 103/12 & $3.4\!\cdot\!10^{-19}$ & 6/6 & 90 & 62 & \cmark & 102/13 & \cmark \\
UniDepth V2 B & 45/3 & $1.3\!\cdot\!10^{-10}$ & 6/6 & 96 & 88 & \cmark & 50/10 & \cmark \\
UniDepth V2 L & 13/4 & 0.049 & 4/6 & 98 & 94 & \xmark & 14/2 & \cmark \\
\midrule
VGGT-$\Omega$ 1B$^\dagger$ & 26/7 & $1.3\!\cdot\!10^{-3}$ & 4/6 & 96 & 89 & \cmark & 26/8 & \cmark \\
\bottomrule
\end{tabular}
\end{table*}

\begin{figure}[t]
  \centering
  \includegraphics[width=\linewidth]{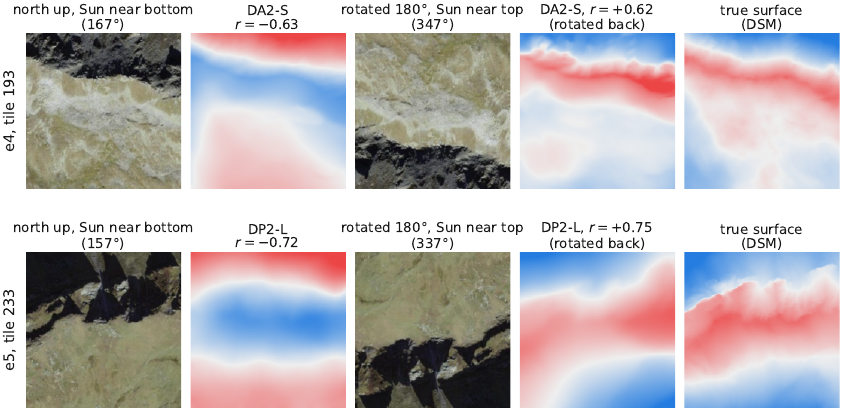}
  \caption{Two Earth tiles as published, north up, and rotated by $180^\circ$, for DA2-S and DP2-L (the model with the
  largest gain). Each tile is the clearest such case for its model among the tiles lit from within $30^\circ$ of the
  bottom. \copyright\,swisstopo.}
  \label{fig:s-earth-example}
\end{figure}

\paragraph{Full results.}
\Cref{tab:s-earth} gives every model on both inputs. On the native RGB input, \ENConfRGB of the \ENDen Mars-2-confirmed
models are confirmed (\EShareRGB\%; rule 70\%), \ENHolm after Holm correction, and \ENBlockRGB with the block-constant
light. On the grey input, \ENConfGrey are confirmed, and \ENBlockGrey with the block-constant light; the net flip rates
of the two inputs are similar, so we draw no conclusion about colour. Every confirmed model's tuning curve peaks within
{\ETuneMax}$^\circ$ of the top, and \ENSiteMin of the \ENConfRGB reach the smallest $p$ that six blocks allow in the
site-level test (0.016). \Cref{fig:s-earth-example} shows two tiles that flip.

\begin{figure}[t]
  \centering
  \includegraphics[width=\linewidth]{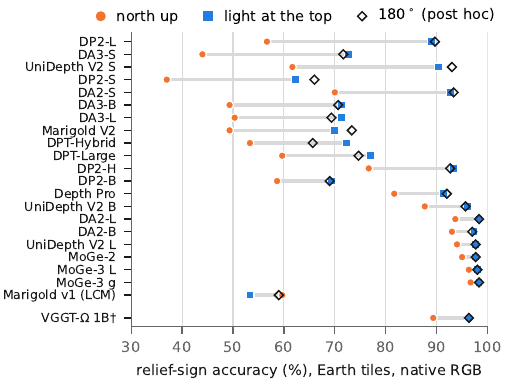}
  \caption{Relief-sign accuracy on the Swiss tiles (native RGB), as published with north up (orange) and rotated so
  that the fitted light is at the top (blue): exploratory, labelled so in advance. Diamonds: a plain $180^\circ$
  rotation, post hoc.}
  \label{fig:earth-native}
\end{figure}

\Cref{fig:earth-native} gives, for every model, the accuracy on the tiles as published, with the fitted light at the top,
and after a plain $180^\circ$ rotation.

\paragraph{Trees and buildings (exploratory).}
The surface model includes trees and buildings. We measured, per tile, the share of pixels at least 3\,m above the
bare ground of the swissALTI3D model~\cite{swissalti3d}, and split the tiles at the median share (\ECanMed\%). The
definition was written down before the shares were computed but after the main result, and it replaces the ``forest''
of the advance specification by any cover above 3\,m. On the grey input, the net flip rate is higher in the
less-covered half for \ECanLessGrey of the 21 models (sign test $p$\,\ECanPGrey); on the native RGB input for
\ECanLessRGB of the 21 ($p$\,=\,\ECanPRGBTie), or of the \ECanNRGB that differ once the one tie is dropped
($p$\,=\,\ECanPRGB). Cover differs mostly between blocks (from
\ECanBlockMin\% to \ECanBlockMax\% per block), so this comparison is confounded with the type of terrain.

\section{Relighting control: protocol and full results}
\label{sec:s-relight}

\begin{table*}[tp]
  \caption{Relighting control, per model. $b/c$: light flips with the terrain fixed (prior direction / opposite);
  conf.: per-model rule of the main text; $b_g/c_g$: geometry flips with the light at the top (terrain correct at
  $0^\circ$ and wrong at $180^\circ$ / the reverse). $^*$Not among the \RNDen Mars-2-confirmed models.
  $^\dagger$Reported separately.}
  \label{tab:s-relight}
  \centering
  \scriptsize
  \begin{tabular}{@{}lrccrccrcc@{}}
\toprule
 & \multicolumn{3}{c}{Mars-2 renders (primary)} & \multicolumn{3}{c}{Moon renders} & \multicolumn{3}{c}{Earth renders} \\
\cmidrule(lr){2-4}\cmidrule(lr){5-7}\cmidrule(l){8-10}
Model & $b/c$ & conf. & $b_g/c_g$ & $b/c$ & conf. & $b_g/c_g$ & $b/c$ & conf. & $b_g/c_g$ \\
\midrule
DA2-S & 139/5 & yes & 33/26 & 167/6 & yes & 36/38 & 108/4 & yes & 14/12 \\
DA2-B & 146/4 & yes & 29/26 & 101/6 & yes & 48/27 & 9/5 & no & 9/8 \\
DA2-L & 125/9 & yes & 36/27 & 123/1 & yes & 45/17 & 5/5 & no & 4/7 \\
DA3-S & 142/2 & yes & 47/46 & 88/11 & yes & 36/43 & 122/17 & yes & 54/60 \\
DA3-B & 81/17 & yes & 52/58 & 91/20 & yes & 44/49 & 136/12 & yes & 64/46 \\
DA3-L & 96/8 & yes & 38/37 & 141/8 & yes & 41/44 & 145/6 & yes & 43/30 \\
MoGe-2 & 76/5 & yes & 28/19 & 101/4 & yes & 30/25 & 16/3 & yes & 1/5 \\
MoGe-3 L & 68/10 & yes$^*$ & 32/26 & 81/8 & yes$^*$ & 41/27 & 6/10 & no$^*$ & 2/12 \\
MoGe-3 g & 196/6 & yes & 18/28 & 181/1 & yes & 46/31 & 40/1 & yes & 2/2 \\
DPT-Hybrid & 99/14 & yes & 36/40 & 112/9 & yes & 40/42 & 142/5 & yes & 34/45 \\
DPT-Large & 136/25 & yes & 51/53 & 161/4 & yes & 32/40 & 166/9 & yes & 29/27 \\
Depth Pro & 62/21 & yes$^*$ & 43/37 & 71/28 & yes$^*$ & 36/34 & 59/12 & yes$^*$ & 23/23 \\
DP2-S & 72/11 & yes$^*$ & 27/44 & 63/7 & yes$^*$ & 25/30 & 89/20 & yes$^*$ & 32/45 \\
DP2-B & 74/25 & yes$^*$ & 68/59 & 64/20 & yes$^*$ & 53/40 & 78/42 & yes$^*$ & 61/46 \\
DP2-L & 97/14 & yes & 28/32 & 57/17 & yes & 24/43 & 163/11 & yes & 15/23 \\
DP2-H & 143/0 & yes & 23/26 & 175/0 & yes & 15/17 & 153/1 & yes & 6/11 \\
Marigold v1 (LCM) & 105/7 & yes & 46/38 & 104/23 & yes & 57/52 & 80/11 & yes & 42/35 \\
Marigold V2 & 200/7 & yes & 30/37 & 115/17 & yes & 48/43 & 159/9 & yes & 11/27 \\
UniDepth V2 S & 65/10 & yes & 36/28 & 67/20 & yes & 31/30 & 109/12 & yes & 29/33 \\
UniDepth V2 B & 89/13 & yes & 34/41 & 104/2 & yes & 22/25 & 48/12 & yes & 19/18 \\
UniDepth V2 L & 96/8 & yes & 21/28 & 101/12 & yes & 49/25 & 15/18 & no & 16/18 \\
\midrule
VGGT-$\Omega$ 1B$^\dagger$ & 145/9 & yes$^*$ & 31/44 & 105/4 & yes$^*$ & 36/40 & 58/2 & yes$^*$ & 2/4 \\
\bottomrule
\end{tabular}
\end{table*}

\paragraph{Protocol.}
The test, with its decision rule, was written down before any render was made; the
dated text and the hashes of the code and of the output of the single analysis run are released. It uses the
\RNTiles confirmatory tiles of the main text (Mars-2, Moon, Earth) and only their height models. Each $363\times363$
height window is shaded with the Lambertian model of the synthetic probe at its true pixel spacing (normals from the
height gradient in metres, light elevation $45^\circ$, albedo 0.8, ambient 0.1, attached shadows only, uniform albedo,
no texture or noise), cut to the central $256\times256$ pixels, upsampled to $512\times512$ and converted with the grey
pipeline of the main text. Each tile gives 13 images: the light at 12 azimuths ($0^\circ$ at the image top, steps of
$30^\circ$) with the terrain fixed, and the render lit from the bottom turned by exactly $180^\circ$, so that the
terrain is turned and the light is at the top. The true height is cut and turned in the same way. The light flip
compares the light at $0^\circ$ and $180^\circ$ on the same terrain ($b$, $c$); the geometry flip compares the terrain
at $0^\circ$ and $180^\circ$ under the same top light ($b_g$, $c_g$). The per-model rule is that of the main text;
the decision uses the Mars-2 renders and the 70\% rule on the \RNDen Mars-2-confirmed models. A pilot on the
exploratory Mars-1 tiles with one model checked only the code and the renders. Undefined correlations, which occur only for three
Depth Pro 2 models on the Earth renders, count as wrong signs; dropping those tiles changes no decision.

\paragraph{Results.}
\Cref{tab:s-relight} gives the counts. On the Mars-2 renders all \RNDen models are confirmed (\RNHolmMars
with the correction for 21 models, \RNSiteMars with a site-level sign-flip $p<0.05$), on the Moon renders
\RNConfMoon and on the Earth renders \RNConfEarth (\RNHolmEarth with the correction). All 21 models
are confirmed on the Mars-2 renders and on the Moon renders, including the four outside the
denominator. For every confirmed model on every set the
net light-flip rate exceeds the net geometry-flip rate, and the interval of the geometry-flip rate contains zero in
\RNGeoCIZero of the \RNLightGeoAll cases. A cosine fit of accuracy against the light azimuth peaks within
{\RTuneMax}$^\circ$ of the top for every Mars-2-confirmed model on each set where it is confirmed. In an exploratory comparison over the 21 models, the net
light-flip rate on the renders and the net flip rate on the real images of the same set agree well: Spearman
\RRhoMars (95\% CI \RCIMars) on Mars-2, \RRhoMoon (\RCIMoon) on the Moon and \RRhoEarth (\RCIEarth) on Earth.

\section{Training light: protocol and full results}
\label{sec:s-training-light}

\paragraph{Order and what was known.}
The specification was written after all other results of this paper and before any training data were downloaded. DA2-S and
DPT-Hybrid were already known to have the prior on the test sets, which are not new; the trained networks are.
Implementation details that the specification left open were fixed before any training. A short pilot (one seed not used
later) checked the code, the loss and the sign accuracy on the validation windows; no flip count was computed. All 15
networks of a model were trained and scored before its flip counts were computed, in one run of a fixed script.
DPT-Hybrid was trained after the DA2-S result was known, as specified, with unchanged settings and rules. The specified
control, a U-Net trained from random weights, was run last, after both results were known, also with unchanged settings and
rules. The rules are applied to each model separately; DA2-S is the primary one.

\paragraph{Training data.}
The heights are swissALTI3D~\cite{swissalti3d} (bare earth, 2\,m) from 40 training and 5 validation blocks of $10\times10$\,km, drawn in the
random order of the Earth test after its last candidate and accepted by the same relief rule. No block is shared with
the Earth test; six training blocks and one validation block touch a test block at an edge or corner. The windows are cut
as for the Earth tiles: 2000 for training and 250 for validation. Each training image is a Lambertian render with attached
shadows only, with a random terrain rotation, a light elevation of $20^\circ$--$70^\circ$, an ambient term of 0.05--0.3, a
smooth random albedo of 0.5--1.0 and Gaussian noise (SD up to 0.03). With the same seed, the three conditions differ
only in the light azimuth: uniform in $\pm60^\circ$ around the top (Top), around the bottom (Bottom), or over the full
circle (All). No flip or other augmentation is used.

\paragraph{Training.}
All weights of DA2-S and DPT-Hybrid are trained from the released checkpoint with AdamW (learning rate $5\times10^{-6}$ for the encoder and
$5\times10^{-5}$ for the decoder, weight decay 0.01, batch 8, 3000 steps, cosine decay). The loss is the mean squared error
between the predicted closeness and the true height, both plane-detrended and standardised per image. The last step is
used; no checkpoint is selected. Each condition has five seeds. The U-Net has a ResNet-18 encoder and starts from random
weights; it is trained with the same data, loss, optimiser and schedule, but with learning rate $3\times10^{-4}$, batch 16 and
20\,000 steps. DA2-S and DPT-Hybrid were trained on the Mac. All 15 U-Nets were trained on the GPU server (RTX A5000), as the
specification allowed if training on the Mac took too long; 12 training images made on both machines were identical. All
networks were tested on the Mac.

\paragraph{Entry condition.}
A network counts for the rules if its relief-sign accuracy on the validation windows, under the light of its own
condition, is at least 80\%. All 45 networks pass: at least \TOwnMinSide\% for Top and Bottom and \TOwnMinAll\% for All.

\begin{table*}[tp]
  \caption{Training light, per network. Own: relief-sign accuracy on the validation windows under the light of the
  network's own condition. SD: spread of the plane-detrended output there, relative to the released checkpoint (median).
  Photos: median correlation with the output of the released checkpoint on 200 ordinary photographs. Neither applies to the
  U-Net, which has no released checkpoint. The other columns give $b/c$;
  $^{\uparrow}$: confirmed; $^{\downarrow}$: confirmed in the reverse direction; $^{0}$: 95\% interval of the net flip
  rate within $\pm0.15$. A network can carry two marks.}
  \label{tab:s-training-light}
  \centering\scriptsize\setlength{\tabcolsep}{4pt}
  \begin{tabular}{@{}llrrrrrrrrr@{}}
\toprule
& & & & & \multicolumn{2}{c}{Mars-2} & \multicolumn{2}{c}{Moon} & \multicolumn{2}{c}{Earth} \\
\cmidrule(lr){6-7}\cmidrule(lr){8-9}\cmidrule(l){10-11}
Model & Light & own & SD & photos & renders & images & renders & images & renders & images \\
\midrule
DA2-S & released & -- & 1.0 & -- & 139/5$^{\uparrow}$ & 176/4$^{\uparrow}$ & 167/6$^{\uparrow}$ & 128/8$^{\uparrow}$ & 108/4$^{\uparrow}$ & 86/8$^{\uparrow}$ \\
 & Top, seed 0 & 100\% & 3.9 & 0.95 & 300/0$^{\uparrow}$ & 265/20$^{\uparrow}$ & 273/0$^{\uparrow}$ & 253/11$^{\uparrow}$ & 289/0$^{\uparrow}$ & 245/10$^{\uparrow}$ \\
 & Top, seed 1 & 100\% & 4.2 & 0.95 & 300/0$^{\uparrow}$ & 263/19$^{\uparrow}$ & 273/0$^{\uparrow}$ & 251/10$^{\uparrow}$ & 290/0$^{\uparrow}$ & 245/8$^{\uparrow}$ \\
 & Top, seed 2 & 100\% & 4.0 & 0.95 & 299/0$^{\uparrow}$ & 259/18$^{\uparrow}$ & 273/0$^{\uparrow}$ & 254/11$^{\uparrow}$ & 292/0$^{\uparrow}$ & 248/10$^{\uparrow}$ \\
 & Top, seed 3 & 100\% & 4.0 & 0.96 & 299/0$^{\uparrow}$ & 264/13$^{\uparrow}$ & 273/0$^{\uparrow}$ & 257/9$^{\uparrow}$ & 287/0$^{\uparrow}$ & 255/7$^{\uparrow}$ \\
 & Top, seed 4 & 100\% & 4.0 & 0.95 & 300/0$^{\uparrow}$ & 269/14$^{\uparrow}$ & 273/0$^{\uparrow}$ & 250/11$^{\uparrow}$ & 298/0$^{\uparrow}$ & 252/11$^{\uparrow}$ \\
 & Bottom, seed 0 & 100\% & 3.6 & 0.93 & 0/296$^{\downarrow}$ & 17/263$^{\downarrow}$ & 0/273$^{\downarrow}$ & 18/248$^{\downarrow}$ & 0/283$^{\downarrow}$ & 20/249$^{\downarrow}$ \\
 & Bottom, seed 1 & 100\% & 3.4 & 0.94 & 0/298$^{\downarrow}$ & 23/262$^{\downarrow}$ & 0/273$^{\downarrow}$ & 19/247$^{\downarrow}$ & 0/286$^{\downarrow}$ & 21/248$^{\downarrow}$ \\
 & Bottom, seed 2 & 100\% & 3.6 & 0.94 & 0/298$^{\downarrow}$ & 25/256$^{\downarrow}$ & 0/273$^{\downarrow}$ & 16/251$^{\downarrow}$ & 0/287$^{\downarrow}$ & 17/233$^{\downarrow}$ \\
 & Bottom, seed 3 & 100\% & 3.5 & 0.92 & 0/299$^{\downarrow}$ & 20/258$^{\downarrow}$ & 0/273$^{\downarrow}$ & 15/248$^{\downarrow}$ & 0/281$^{\downarrow}$ & 21/238$^{\downarrow}$ \\
 & Bottom, seed 4 & 100\% & 3.5 & 0.93 & 0/299$^{\downarrow}$ & 15/261$^{\downarrow}$ & 0/273$^{\downarrow}$ & 17/246$^{\downarrow}$ & 0/287$^{\downarrow}$ & 19/245$^{\downarrow}$ \\
 & All, seed 0 & 97\% & 4.8 & 0.96 & 14/95$^{\downarrow}$ & 13/63$^{\downarrow}$ & 6/33$^{\downarrow}$ & 6/57$^{\downarrow}$ & 2/2$^{0}$ & 11/28 \\
 & All, seed 1 & 97\% & 3.8 & 0.95 & 30/68$^{\downarrow}$ & 15/33$^{0}$ & 10/8$^{0}$ & 13/27$^{0}$ & 1/4$^{0}$ & 23/26$^{0}$ \\
 & All, seed 2 & 96\% & 4.5 & 0.94 & 85/16$^{\uparrow}$ & 19/22$^{0}$ & 28/2$^{\uparrow}$ & 12/18$^{0}$ & 2/2$^{0}$ & 58/6$^{\uparrow}$ \\
 & All, seed 3 & 97\% & 4.4 & 0.96 & 28/87$^{\downarrow}$ & 15/32$^{0}$ & 4/17$^{\downarrow}$$^{0}$ & 11/57$^{\downarrow}$ & 1/2$^{0}$ & 15/24$^{0}$ \\
 & All, seed 4 & 97\% & 4.1 & 0.96 & 39/66 & 20/38$^{0}$ & 14/11$^{0}$ & 11/23$^{0}$ & 1/1$^{0}$ & 34/10$^{\uparrow}$ \\
\midrule
DPT-Hybrid & released & -- & 1.0 & -- & 99/14$^{\uparrow}$ & 139/15$^{\uparrow}$ & 112/9$^{\uparrow}$ & 88/37$^{\uparrow}$ & 142/5$^{\uparrow}$ & 86/34$^{\uparrow}$ \\
 & Top, seed 0 & 100\% & 2.7 & 0.92 & 295/0$^{\uparrow}$ & 262/14$^{\uparrow}$ & 273/0$^{\uparrow}$ & 237/16$^{\uparrow}$ & 294/0$^{\uparrow}$ & 210/10$^{\uparrow}$ \\
 & Top, seed 1 & 100\% & 2.8 & 0.92 & 294/0$^{\uparrow}$ & 268/16$^{\uparrow}$ & 273/0$^{\uparrow}$ & 234/15$^{\uparrow}$ & 293/0$^{\uparrow}$ & 216/7$^{\uparrow}$ \\
 & Top, seed 2 & 100\% & 2.7 & 0.92 & 295/0$^{\uparrow}$ & 266/12$^{\uparrow}$ & 273/0$^{\uparrow}$ & 238/11$^{\uparrow}$ & 294/0$^{\uparrow}$ & 213/9$^{\uparrow}$ \\
 & Top, seed 3 & 99\% & 2.6 & 0.93 & 294/0$^{\uparrow}$ & 266/11$^{\uparrow}$ & 273/0$^{\uparrow}$ & 235/15$^{\uparrow}$ & 296/0$^{\uparrow}$ & 201/11$^{\uparrow}$ \\
 & Top, seed 4 & 100\% & 2.5 & 0.92 & 288/0$^{\uparrow}$ & 267/16$^{\uparrow}$ & 273/0$^{\uparrow}$ & 234/14$^{\uparrow}$ & 295/0$^{\uparrow}$ & 206/11$^{\uparrow}$ \\
 & Bottom, seed 0 & 100\% & 2.2 & 0.91 & 0/296$^{\downarrow}$ & 14/269$^{\downarrow}$ & 0/273$^{\downarrow}$ & 15/236$^{\downarrow}$ & 0/281$^{\downarrow}$ & 11/215$^{\downarrow}$ \\
 & Bottom, seed 1 & 100\% & 2.0 & 0.92 & 0/292$^{\downarrow}$ & 13/267$^{\downarrow}$ & 0/273$^{\downarrow}$ & 16/237$^{\downarrow}$ & 0/278$^{\downarrow}$ & 10/222$^{\downarrow}$ \\
 & Bottom, seed 2 & 100\% & 2.0 & 0.85 & 0/294$^{\downarrow}$ & 15/267$^{\downarrow}$ & 0/273$^{\downarrow}$ & 12/237$^{\downarrow}$ & 0/275$^{\downarrow}$ & 16/226$^{\downarrow}$ \\
 & Bottom, seed 3 & 100\% & 2.1 & 0.91 & 0/295$^{\downarrow}$ & 17/266$^{\downarrow}$ & 0/273$^{\downarrow}$ & 12/238$^{\downarrow}$ & 1/282$^{\downarrow}$ & 13/219$^{\downarrow}$ \\
 & Bottom, seed 4 & 100\% & 2.5 & 0.91 & 0/296$^{\downarrow}$ & 14/268$^{\downarrow}$ & 0/273$^{\downarrow}$ & 14/236$^{\downarrow}$ & 0/281$^{\downarrow}$ & 9/232$^{\downarrow}$ \\
 & All, seed 0 & 93\% & 2.9 & 0.91 & 73/26$^{\uparrow}$ & 43/36 & 30/40$^{0}$ & 11/68$^{\downarrow}$ & 16/11$^{0}$ & 23/14$^{0}$ \\
 & All, seed 1 & 91\% & 2.8 & 0.91 & 56/25$^{\uparrow}$ & 33/23$^{0}$ & 28/42 & 14/53$^{\downarrow}$ & 20/4$^{\uparrow}$$^{0}$ & 21/18$^{0}$ \\
 & All, seed 2 & 91\% & 3.0 & 0.91 & 74/24$^{\uparrow}$ & 48/20$^{\uparrow}$ & 32/27$^{0}$ & 23/32$^{0}$ & 17/6$^{0}$ & 24/16$^{0}$ \\
 & All, seed 3 & 89\% & 2.5 & 0.91 & 70/22$^{\uparrow}$ & 47/23$^{\uparrow}$ & 50/25$^{\uparrow}$ & 19/41 & 8/14$^{0}$ & 29/18$^{0}$ \\
 & All, seed 4 & 93\% & 2.5 & 0.92 & 72/15$^{\uparrow}$ & 41/18$^{\uparrow}$ & 30/25$^{0}$ & 14/40$^{\downarrow}$ & 12/10$^{0}$ & 26/19$^{0}$ \\
\midrule
U-Net & Top, seed 0 & 100\% & -- & -- & 293/0$^{\uparrow}$ & 257/12$^{\uparrow}$ & 273/0$^{\uparrow}$ & 244/14$^{\uparrow}$ & 289/0$^{\uparrow}$ & 215/33$^{\uparrow}$ \\
 & Top, seed 1 & 100\% & -- & -- & 291/0$^{\uparrow}$ & 250/13$^{\uparrow}$ & 273/0$^{\uparrow}$ & 244/14$^{\uparrow}$ & 289/0$^{\uparrow}$ & 216/40$^{\uparrow}$ \\
 & Top, seed 2 & 100\% & -- & -- & 294/0$^{\uparrow}$ & 251/15$^{\uparrow}$ & 273/0$^{\uparrow}$ & 251/13$^{\uparrow}$ & 290/0$^{\uparrow}$ & 212/40$^{\uparrow}$ \\
 & Top, seed 3 & 100\% & -- & -- & 295/0$^{\uparrow}$ & 252/11$^{\uparrow}$ & 273/0$^{\uparrow}$ & 241/16$^{\uparrow}$ & 285/0$^{\uparrow}$ & 207/43$^{\uparrow}$ \\
 & Top, seed 4 & 100\% & -- & -- & 295/0$^{\uparrow}$ & 258/12$^{\uparrow}$ & 273/0$^{\uparrow}$ & 246/14$^{\uparrow}$ & 290/0$^{\uparrow}$ & 221/36$^{\uparrow}$ \\
 & Bottom, seed 0 & 100\% & -- & -- & 0/297$^{\downarrow}$ & 15/264$^{\downarrow}$ & 0/273$^{\downarrow}$ & 14/244$^{\downarrow}$ & 0/288$^{\downarrow}$ & 27/227$^{\downarrow}$ \\
 & Bottom, seed 1 & 100\% & -- & -- & 0/298$^{\downarrow}$ & 11/267$^{\downarrow}$ & 0/273$^{\downarrow}$ & 15/243$^{\downarrow}$ & 0/292$^{\downarrow}$ & 31/228$^{\downarrow}$ \\
 & Bottom, seed 2 & 100\% & -- & -- & 0/296$^{\downarrow}$ & 17/247$^{\downarrow}$ & 0/273$^{\downarrow}$ & 15/242$^{\downarrow}$ & 0/285$^{\downarrow}$ & 38/219$^{\downarrow}$ \\
 & Bottom, seed 3 & 100\% & -- & -- & 0/298$^{\downarrow}$ & 14/260$^{\downarrow}$ & 0/273$^{\downarrow}$ & 14/243$^{\downarrow}$ & 0/286$^{\downarrow}$ & 30/229$^{\downarrow}$ \\
 & Bottom, seed 4 & 100\% & -- & -- & 0/299$^{\downarrow}$ & 17/252$^{\downarrow}$ & 0/273$^{\downarrow}$ & 15/246$^{\downarrow}$ & 1/278$^{\downarrow}$ & 37/213$^{\downarrow}$ \\
 & All, seed 0 & 95\% & -- & -- & 65/52 & 20/23$^{0}$ & 22/35$^{0}$ & 25/16$^{0}$ & 12/11$^{0}$ & 29/27$^{0}$ \\
 & All, seed 1 & 94\% & -- & -- & 48/80$^{\downarrow}$ & 21/26$^{0}$ & 14/49$^{\downarrow}$ & 6/21$^{\downarrow}$$^{0}$ & 6/12$^{0}$ & 14/38$^{\downarrow}$$^{0}$ \\
 & All, seed 2 & 95\% & -- & -- & 85/43$^{\uparrow}$ & 35/12$^{\uparrow}$$^{0}$ & 50/6$^{\uparrow}$ & 18/6$^{0}$ & 5/2$^{0}$ & 25/17$^{0}$ \\
 & All, seed 3 & 94\% & -- & -- & 56/80 & 17/22$^{0}$ & 20/23$^{0}$ & 6/7$^{0}$ & 2/7$^{0}$ & 23/32$^{0}$ \\
 & All, seed 4 & 93\% & -- & -- & 53/64$^{0}$ & 23/20$^{0}$ & 22/27$^{0}$ & 22/15$^{0}$ & 6/13$^{0}$ & 43/15$^{\uparrow}$ \\
\bottomrule
\end{tabular}
\end{table*}

\begin{table*}[tp]
  \caption{Networks trained under light from all directions, and the released checkpoints: net flip rate with its 95\%
  interval, and relief-sign accuracy (\%) with the light from the top / from the bottom.}
  \label{tab:s-training-all}
  \centering\footnotesize\setlength{\tabcolsep}{4pt}
  \begin{tabular}{@{}llcccccc@{}}
\toprule
& & \multicolumn{2}{c}{Mars-2 renders} & \multicolumn{2}{c}{Mars-2 images} & Moon renders & Earth renders \\
\cmidrule(lr){3-4}\cmidrule(lr){5-6}\cmidrule(lr){7-7}\cmidrule(l){8-8}
Model & Light & net rate [95\% CI] & accuracy & net rate [95\% CI] & accuracy & accuracy & accuracy \\
\midrule
DA2-S & released & $+0.45$ [$+0.29$, $+0.56$] & 75 / 31 & $+0.57$ [$+0.41$, $+0.71$] & 77 / 19 & 75 / 16 & 92 / 58 \\
 & All, seed 0 & $-0.27$ [$-0.37$, $-0.17$] & 42 / 69 & $-0.17$ [$-0.26$, $-0.08$] & 61 / 78 & 10 / 19 & 99 / 99 \\
 & All, seed 1 & $-0.13$ [$-0.28$, $+0.08$] & 50 / 63 & $-0.06$ [$-0.13$, $+0.02$] & 72 / 78 & 12 / 12 & 99 / 100 \\
 & All, seed 2 & $+0.23$ [$+0.10$, $+0.38$] & 75 / 52 & $-0.01$ [$-0.09$, $+0.07$] & 76 / 77 & 18 / 9 & 99 / 99 \\
 & All, seed 3 & $-0.20$ [$-0.37$, $-0.00$] & 49 / 68 & $-0.06$ [$-0.14$, $+0.03$] & 71 / 77 & 10 / 14 & 99 / 99 \\
 & All, seed 4 & $-0.09$ [$-0.24$, $+0.07$] & 55 / 64 & $-0.06$ [$-0.15$, $+0.02$] & 70 / 76 & 14 / 12 & 100 / 100 \\
\midrule
DPT-Hybrid & released & $+0.28$ [$+0.12$, $+0.44$] & 62 / 33 & $+0.41$ [$+0.31$, $+0.53$] & 76 / 35 & 68 / 30 & 79 / 34 \\
 & All, seed 0 & $+0.16$ [$+0.01$, $+0.31$] & 71 / 55 & $+0.02$ [$-0.15$, $+0.19$] & 67 / 65 & 36 / 40 & 94 / 92 \\
 & All, seed 1 & $+0.10$ [$+0.01$, $+0.21$] & 70 / 60 & $+0.03$ [$-0.07$, $+0.15$] & 66 / 63 & 37 / 42 & 97 / 91 \\
 & All, seed 2 & $+0.17$ [$+0.01$, $+0.29$] & 73 / 57 & $+0.09$ [$-0.05$, $+0.23$] & 73 / 63 & 39 / 37 & 95 / 92 \\
 & All, seed 3 & $+0.16$ [$+0.06$, $+0.27$] & 71 / 55 & $+0.08$ [$-0.06$, $+0.25$] & 70 / 62 & 43 / 34 & 94 / 96 \\
 & All, seed 4 & $+0.19$ [$+0.08$, $+0.31$] & 72 / 53 & $+0.08$ [$-0.05$, $+0.20$] & 67 / 60 & 40 / 38 & 94 / 93 \\
\midrule
U-Net & All, seed 0 & $+0.04$ [$-0.11$, $+0.20$] & 63 / 59 & $-0.01$ [$-0.08$, $+0.07$] & 80 / 81 & 20 / 25 & 95 / 95 \\
 & All, seed 1 & $-0.11$ [$-0.20$, $-0.01$] & 56 / 67 & $-0.02$ [$-0.08$, $+0.05$] & 78 / 80 & 20 / 33 & 95 / 97 \\
 & All, seed 2 & $+0.14$ [$+0.05$, $+0.22$] & 66 / 52 & $+0.08$ [$+0.00$, $+0.15$] & 82 / 74 & 29 / 13 & 99 / 98 \\
 & All, seed 3 & $-0.08$ [$-0.23$, $+0.06$] & 54 / 62 & $-0.02$ [$-0.06$, $+0.03$] & 76 / 77 & 19 / 20 & 97 / 99 \\
 & All, seed 4 & $-0.04$ [$-0.14$, $+0.08$] & 57 / 60 & $+0.01$ [$-0.04$, $+0.07$] & 81 / 80 & 23 / 25 & 93 / 95 \\
\bottomrule
\end{tabular}
\end{table*}

\paragraph{Results.}
\Cref{tab:s-training-light} gives the counts. Every Top network is confirmed and every Bottom network is confirmed in the
reverse direction on all six sets. Of the All networks, the interval criterion is met on the Mars-2 renders by
\TZeroRenD of 5 (DA2-S), \TZeroRenH of 5 (DPT-Hybrid) and \TZeroRenU of 5 (U-Net), on the Mars-2 images by \TZeroImgD, \TZeroImgH and
\TZeroImgU, on the Moon renders by \TZeroMoonRenD, \TZeroMoonRenH and \TZeroMoonRenU, on the Moon images by \TZeroMoonImgD,
\TZeroMoonImgH and \TZeroMoonImgU, on the Earth renders by \TZeroEarthRenD, \TZeroEarthRenH and \TZeroEarthRenU, and on the Earth
images by \TZeroEarthImgD, \TZeroEarthImgH and \TZeroEarthImgU. On the
Mars-2 renders \TAllUpD DA2-S network is confirmed and \TAllDownD are confirmed in the reverse direction; for DPT-Hybrid all
\TAllUpH are confirmed; for the U-Net \TAllUpU is confirmed and \TAllDownU is confirmed in the reverse direction.

A small net rate means a removed prior only if the network still reads the relief (\cref{tab:s-training-all}). This is so
on the Earth renders (at least \TEarthAccMin\% under either light). On the Mars-2 renders the All networks reach
\TMarsAccMin--\TMarsAccMax\%, and on the Moon renders at most \TMoonAccMax\%, below chance: there they invert most tiles
whatever the light.

\paragraph{Side effects.}
Fine-tuning enlarges the response to the validation terrain: the output spread is \TSDMinD--\TSDMaxD times that of the released
checkpoint for DA2-S and \TSDMinH--\TSDMaxH times for DPT-Hybrid. On the 200 test photographs of BSDS500~\cite{arbelaez2011bsds} the median
correlation with the released checkpoint stays at \TPhMinD--\TPhMaxD and \TPhMinH--\TPhMaxH.

\section{Post-hoc robustness analyses}
\label{sec:s-posthoc}

These analyses were added after all results were known. They use only the stored scores and tiles;
no model was run again. The pre-specified decisions are unchanged.

\paragraph{Leaving out one site.}
We repeated the flip test without each site or block in turn, with the same per-model rule ($p<0.01$, $b>c$, and $b>c$
in at least four sites). With five sites left, four is a stricter demand than in the original rule, so
\cref{tab:s-loso} also gives the counts for three of five. For the Moon and Earth the denominator stays at the \RNDen
models confirmed on all of Mars-2. On Mars-2 none of these \RNDen is ever lost; Depth Pro is added without t4, and DP2-S
and MoGe-3 L without t9. On the Moon the losses are UniDepth V2 B (without m1, m2, m4, m5 or m6), UniDepth V2 L
(without m1, m2, m4 or m6) and MoGe-2 (without m6). On Earth, DA2-B accounts for every change. Under the original rule
the 70\% is met in \PLosoMoonPass of 6 cases on the Moon and in \PLosoEarthPass of 6 on Earth; with three of five sites,
in \PLosoThreeMoonPass and \PLosoThreeEarthPass.

\begin{table}[t]
  \caption{Models confirmed when one site or block is left out (out), with $b>c$ required in at least four or at least
  three of the five others. With all six: 17, 14 and 12.}
  \label{tab:s-loso}
  \centering\small\setlength{\tabcolsep}{4pt}
  \begin{tabular}{@{}lrrlrrlrr@{}}
\toprule
\multicolumn{3}{c}{Mars-2 (of 21)} & \multicolumn{3}{c}{Moon (of 17)} & \multicolumn{3}{c}{Earth (of 17)} \\
\cmidrule(r){1-3}\cmidrule(lr){4-6}\cmidrule(l){7-9}
out & $\ge4$ & $\ge3$ & out & $\ge4$ & $\ge3$ & out & $\ge4$ & $\ge3$ \\
\midrule
t4 & 18 & 18 & m1 & 12 & 13 & e1 & 12 & 13 \\
t5 & 17 & 17 & m2 & 12 & 12 & e2 & 11 & 12 \\
t6 & 17 & 17 & m3 & 14 & 14 & e3 & 12 & 13 \\
t7 & 17 & 17 & m4 & 12 & 13 & e4 & 11 & 11 \\
t8 & 17 & 17 & m5 & 13 & 13 & e5 & 11 & 11 \\
t9 & 19 & 19 & m6 & 11 & 12 & e6 & 11 & 12 \\
\bottomrule
\end{tabular}
\end{table}

\paragraph{Leaving out one model family.}
Variants of one family are not independent. Without any one family, the transfer to the Moon stays between
\PLofoMoonMin\% and \PLofoMoonMax\% and always meets the 70\%; the transfer to Earth ranges from \PLofoEarthMin\% to
\PLofoEarthMax\% and meets it in \PLofoEarthPass of 8 cases (\cref{tab:s-lofo}). The denominator changes with the family.

\begin{table}[t]
  \caption{Transfer without one model family: models confirmed among the remaining Mars-2-confirmed models.}
  \label{tab:s-lofo}
  \centering\small
  \begin{tabular}{@{}lrr@{}}
\toprule
Family left out & Moon & Earth \\
\midrule
Depth Anything V2 & 11/14 (79\%) & 10/14 (71\%) \\
Depth Anything 3 & 11/14 (79\%) & 9/14 (64\%) \\
MoGe & 12/15 (80\%) & 12/15 (80\%) \\
DPT & 12/15 (80\%) & 10/15 (67\%) \\
Depth Pro & 14/17 (82\%) & 12/17 (71\%) \\
Depth Pro 2 & 12/15 (80\%) & 10/15 (67\%) \\
Marigold & 14/15 (93\%) & 11/15 (73\%) \\
UniDepth V2 & 12/14 (86\%) & 10/14 (71\%) \\
\bottomrule
\end{tabular}
\end{table}

\paragraph{Net and gross flips in the relighting control.}
\Cref{tab:s-gross} gives medians over the 21 models; the counts per model are in \cref{tab:s-relight}. Turning the
terrain changes many signs, in some models as many as moving the light does: DA3-B flips on more Mars-2 renders when the
terrain turns than when the light moves. The two directions nearly cancel, so the net rate is close to zero.

\begin{table}[t]
  \caption{Flip rates on the renders, in \% of the tiles: median over the 21 models of the net rate $(b-c)/n$ and the
  gross rate $(b+c)/n$, and the largest gross rate when the terrain is turned.}
  \label{tab:s-gross}
  \centering\footnotesize\setlength{\tabcolsep}{3pt}
  \begin{tabular}{@{}lrrrrr@{}}
\toprule
 & \multicolumn{2}{c}{light moved} & \multicolumn{3}{c}{terrain turned} \\
\cmidrule(lr){2-3}\cmidrule(l){4-6}
Renders & net & gross & net & gross & largest gross \\
\midrule
Mars-2 & +29.3 & 37.0 & +0.3 & 22.3 & 42.3 (DP2-B) \\
Moon & +34.8 & 40.7 & +0.4 & 27.1 & 39.9 (Marigold v1) \\
Earth & +23.0 & 37.3 & $-$0.7 & 12.7 & 38.0 (DA3-S) \\
\bottomrule
\end{tabular}
\end{table}

\paragraph{The $180^\circ$ rotation, model by model.}
\Cref{tab:s-rot} compares each Earth tile as published with the same tile rotated by $180^\circ$. No light estimate is
used. The mean correlation with the true height rises for all \PRotRPos models, and in every block for \PRotSixBlocks of
them. For Marigold v1 the change is negligible and the accuracy falls slightly. For DP2-L the correlation rises on
\PDPBetter of the 300 tiles. Among its tiles with $|r|>0.2$ in both orientations, \PDPUp change from wrong to right and
\PDPDown the other way.

\begin{table*}[t]
  \caption{Plain $180^\circ$ rotation of the \ENTiles Earth tiles (native RGB). Tiles better: tiles whose $r$ rises.
  Blocks up: blocks whose mean $r$ rises.}
  \label{tab:s-rot}
  \centering\small\setlength{\tabcolsep}{4.5pt}
  \begin{tabular}{@{}lrrrrrrrrr@{}}
\toprule
 & \multicolumn{3}{c}{relief-sign accuracy (\%)} & \multicolumn{6}{c}{correlation $r$ with the true height} \\
\cmidrule(lr){2-4}\cmidrule(l){5-10}
Model & north up & $180^\circ$ & gain & mean, north up & mean, $180^\circ$ & mean change & median change & tiles better & blocks up \\
\midrule
DA2-S & 70.0 & 93.3 & +23.3 & +0.11 & +0.32 & +0.212 & +0.126 & 257 & 6/6 \\
DA2-B & 93.0 & 97.0 & +4.0 & +0.34 & +0.38 & +0.048 & +0.029 & 213 & 6/6 \\
DA2-L & 93.7 & 98.3 & +4.7 & +0.36 & +0.41 & +0.051 & +0.019 & 210 & 4/6 \\
DA3-S & 44.0 & 71.7 & +27.7 & $-$0.03 & +0.11 & +0.135 & +0.108 & 207 & 6/6 \\
DA3-B & 49.3 & 70.7 & +21.3 & $-$0.02 & +0.11 & +0.128 & +0.097 & 206 & 6/6 \\
DA3-L & 50.3 & 69.3 & +19.0 & $-$0.00 & +0.11 & +0.114 & +0.077 & 201 & 6/6 \\
MoGe-2 & 95.0 & 97.7 & +2.7 & +0.34 & +0.39 & +0.048 & +0.027 & 217 & 6/6 \\
MoGe-3 L & 96.3 & 98.0 & +1.7 & +0.35 & +0.40 & +0.046 & +0.030 & 220 & 6/6 \\
MoGe-3 g & 96.7 & 98.3 & +1.7 & +0.39 & +0.43 & +0.039 & +0.016 & 218 & 6/6 \\
DPT-Hybrid & 53.3 & 65.7 & +12.3 & +0.02 & +0.10 & +0.077 & +0.051 & 177 & 6/6 \\
DPT-Large & 59.7 & 74.7 & +15.0 & +0.03 & +0.15 & +0.118 & +0.071 & 201 & 6/6 \\
Depth Pro & 81.7 & 92.0 & +10.3 & +0.21 & +0.31 & +0.104 & +0.059 & 224 & 6/6 \\
DP2-S & 37.0 & 66.0 & +29.0 & $-$0.07 & +0.09 & +0.162 & +0.115 & 210 & 6/6 \\
DP2-B & 58.7 & 69.0 & +10.3 & +0.05 & +0.13 & +0.075 & +0.054 & 187 & 6/6 \\
DP2-L & 56.7 & 89.7 & +33.0 & +0.02 & +0.28 & +0.255 & +0.165 & 249 & 6/6 \\
DP2-H & 76.7 & 92.7 & +16.0 & +0.18 & +0.33 & +0.155 & +0.082 & 228 & 6/6 \\
Marigold v1 (LCM) & 59.7 & 59.0 & $-$0.7 & +0.04 & +0.05 & +0.009 & +0.000 & 150 & 3/6 \\
Marigold V2 & 49.3 & 73.3 & +24.0 & $-$0.02 & +0.15 & +0.169 & +0.133 & 213 & 6/6 \\
UniDepth V2 S & 61.7 & 93.0 & +31.3 & +0.06 & +0.27 & +0.219 & +0.147 & 259 & 6/6 \\
UniDepth V2 B & 87.7 & 95.7 & +8.0 & +0.26 & +0.34 & +0.077 & +0.044 & 225 & 6/6 \\
UniDepth V2 L & 94.0 & 97.7 & +3.7 & +0.35 & +0.39 & +0.046 & +0.018 & 198 & 5/6 \\
\bottomrule
\end{tabular}
\end{table*}

\paragraph{Synthetic shapes against renders of true terrain.}
For each set we compare two Spearman correlations with the net flip rate on the real images: that of the synthetic
shapes and that of the renders of the true terrain. \Cref{tab:s-probe} gives the difference with percentile intervals
from 5000 paired resamples, once of the 21 models and once of the eight families. Over models, the interval
excludes zero on Mars-2 (\PDiffCIMars) and Earth (\PDiffCIEarth) but not on the Moon (\PDiffCIMoon). On Earth the interval over families only just excludes it.

\begin{table}[t]
  \caption{Spearman correlation with the real net flip rate of the same set: synthetic shapes, renders of the true
  terrain, and their difference with 95\% bootstrap intervals.}
  \label{tab:s-probe}
  \centering\scriptsize\setlength{\tabcolsep}{2.5pt}
  \begin{tabular}{@{}lrrrrr@{}}
\toprule
Set & shapes & terrain & diff. & CI, models & CI, families \\
\midrule
Mars-2 & +0.09 & +0.77 & +0.68 & [+0.257, +1.122] & [+0.269, +1.086] \\
Moon & +0.36 & +0.75 & +0.39 & [$-$0.046, +0.843] & [+0.055, +0.731] \\
Earth & $-$0.28 & +0.69 & +0.97 & [+0.341, +1.453] & [+0.002, +1.488] \\
\bottomrule
\end{tabular}
\end{table}

\paragraph{Details of the measurement.}
\begin{itemize}
  \item \emph{Opposite views.} The light is fitted at every rotation, so the chosen top and bottom views need not be
  exactly $180^\circ$ apart. They are $150^\circ$ apart for \POffMars Mars-2, \POffMoon Moon and \POffEarth Earth tiles.
  With the exact opposite of the top view, the same models are confirmed on each set.
  \item \emph{Crop.} The window is 363 pixels wide and the crop 256, so the crops at $0^\circ$ and $180^\circ$ differ by
  one source pixel once aligned. Image and height shift together. The two height crops correlate at \PCropMinMars or
  more on every Mars-2 tile and \PCropMinMoon or more on every Moon tile. On Earth the median is \PCropMedEarth, but
  \PCropBelowEarth tiles lie below 0.99 (minimum \PCropMinEarth). On the
  other \PCropKept tiles the $180^\circ$ rotation still raises the accuracy of \PCropGainPos of the 21 models, by
  \PCropDPGain points for DP2-L.
  \item \emph{Detrending.} Only the prediction is detrended. The detrended prediction is orthogonal to every plane, so
  detrending the true height too would leave the sign of $r$, and with it every flip count, unchanged. The size of $r$
  can differ.
\end{itemize}

\section{Pre-specified test of an image-centre prior}
\label{sec:s-centre}

An exploratory analysis of the real tiles suggested that some models predict the image centre nearer (or farther)
than the border, whatever the terrain. The centre test examines this directly; it was specified before any run.
\begin{itemize}
  \item \textbf{Stimuli.} The models were fed structureless $512\times512$ images: one uniform grey image, 10
  white-noise images and 10 smooth-noise images.
  \item \textbf{Measure.} $D$ is the correlation between the plane-detrended closeness and a centred dome inside the
  inscribed circle. $D>0$ means the centre is predicted nearer.
  \item \textbf{Prediction.} The exploratory analysis regressed each tile's relief-sign accuracy (over 12 rotations)
  on two standardised terrain descriptors: the low-pass height of the central disk minus that of an outer ring (a
  centred dome is positive), and the skewness of the high-pass height. For the \NCentreElig models whose
  centre-descriptor coefficient on Mars-2 had $|t|\ge3$, the sign of $D$ should match the sign of that coefficient.
  The released script \texttt{centre\_covariate.py} reproduces all 21 predicted signs. Depth Pro's sign was
  specified as negative from its inverted output; after the sign correction the same rule predicts positive. With
  the sign as first specified, Depth Pro would disagree, one model fewer, and the outcome is the same.
  \item \textbf{Rule.} At least 15 of the 18 must agree.
\end{itemize}

\NCentreAgree of \NCentreElig agree (\cref{tab:s-centre}), so the prediction is \emph{not} confirmed. Many models do
put the centre of a structureless image farther or nearer than its border, but this does not reliably carry the sign
seen on real terrain. We report the result and draw no conclusion from the exploratory analysis that motivated it.

\begin{table*}[t]
  \caption{Centre test. Predicted: sign from the Mars-2 centre coefficient; n.e.: not eligible.
  Mean $D$ over the 20 noise images, number with $D>0$, two-sided sign test, and $D$ for the uniform grey image.}
  \label{tab:s-centre}
  \centering\small
  \begin{tabular}{@{}lrrrrrr@{}}
\toprule
Model & predicted & mean $D$ & $D>0$ & sign $p$ & uniform $D$ & agrees \\
\midrule
DA2-S & $+$ & $-$0.86 & 0/20 & $2\cdot10^{-6}$ & $-$0.74 & \xmark \\
DA2-B & $+$ & $-$0.82 & 0/20 & $2\cdot10^{-6}$ & $-$0.75 & \xmark \\
DA2-L & $+$ & $-$0.80 & 0/20 & $2\cdot10^{-6}$ & $-$0.73 & \xmark \\
DA3-S & $+$ & +0.66 & 20/20 & $2\cdot10^{-6}$ & $-$0.37 & \cmark \\
DA3-B & $+$ & +0.65 & 20/20 & $2\cdot10^{-6}$ & +0.94 & \cmark \\
DA3-L & $+$ & +0.17 & 11/20 & 0.824 & +0.81 & \cmark \\
MoGe-2 & $+$ & +0.25 & 18/20 & $4\cdot10^{-4}$ & $-$0.39 & \cmark \\
MoGe-3 L & $+$ & $-$0.21 & 10/20 & 1.000 & +0.01 & \xmark \\
MoGe-3 g & $+$ & $-$0.62 & 2/20 & $4\cdot10^{-4}$ & $-$0.55 & \xmark \\
DPT-Hybrid & $+$ & +0.48 & 18/20 & $4\cdot10^{-4}$ & $-$0.26 & \cmark \\
DPT-Large & n.e. & $-$0.09 & 8/20 & 0.503 & $-$0.09 & -- \\
Depth Pro & $+$ & +0.26 & 16/20 & 0.012 & +0.90 & \cmark \\
DP2-S & $+$ & +0.55 & 19/20 & $4\cdot10^{-5}$ & +0.64 & \cmark \\
DP2-B & $+$ & $-$0.21 & 9/20 & 0.824 & +0.42 & \xmark \\
DP2-L & $+$ & +0.32 & 18/20 & $4\cdot10^{-4}$ & +0.20 & \cmark \\
DP2-H & $+$ & +0.48 & 20/20 & $2\cdot10^{-6}$ & +0.71 & \cmark \\
Marigold v1 (LCM) & $-$ & $-$0.37 & 0/20 & $2\cdot10^{-6}$ & $-$0.67 & \cmark \\
Marigold V2 & n.e. & $-$0.68 & 0/20 & $2\cdot10^{-6}$ & $-$0.04 & -- \\
UniDepth V2 S & $-$ & $-$0.61 & 2/20 & $4\cdot10^{-4}$ & $-$0.61 & \cmark \\
UniDepth V2 B & $-$ & $-$0.93 & 0/20 & $2\cdot10^{-6}$ & $-$1.00 & \cmark \\
UniDepth V2 L & n.e. & $-$0.98 & 0/20 & $2\cdot10^{-6}$ & $-$0.89 & -- \\
\midrule
VGGT-$\Omega$ 1B$^\dagger$ & n.e. & $-$0.35 & 2/20 & $4\cdot10^{-4}$ & $-$0.95 & -- \\
\bottomrule
\end{tabular}
\end{table*}

\section{Credits and licences}
\label{sec:s-credits}

\availabilitynote

\paragraph{Images and height models.}
Mars: NASA/JPL/University of Arizona (HiRISE). Moon: NASA/GSFC/Intuitive Machines (LROC). These products are in the public
domain. Earth: SWISSIMAGE, swissSURFACE3D and swissALTI3D, \copyright\,swisstopo; the Earth tiles are not redistributed,
only their coordinates and the code that rebuilds them.

\paragraph{Models.}
All models were used under their own licences, and no weights or predicted maps are redistributed. This work uses
VGGT-$\Omega$~\cite{vggtomega} (Meta FAIR), licensed under the FAIR Noncommercial Research License; its per-image results are
released separately, for noncommercial research only. Depth Pro 2 builds on DINOv3~\cite{simeoni2025dinov3} (Meta), used under
the DINOv3 License.
\end{document}